\documentclass[letterpaper]{article} 
\usepackage{aaai2027}  
\usepackage[hyphens]{url}  
\usepackage{graphicx} 
\usepackage{natbib}  
\usepackage{caption} 
\usepackage{amsmath}
\usepackage{amssymb}
\usepackage{booktabs}
\usepackage{subcaption}
\usepackage{multirow}
\usepackage{enumitem}

\usepackage{helvet}  
\usepackage{courier}  
\usepackage[hyphens]{url}  
\usepackage{graphicx} 
\usepackage{natbib}  
\usepackage{caption} 
\usepackage{algorithm}

\usepackage{algpseudocode}
\usepackage{xspace}
\usepackage{pifont}
\algrenewcommand\algorithmicrequire{\textbf{Input:}}
\algrenewcommand\algorithmicensure{\textbf{Output:}}

\newcommand{\ourmethod}{\textsc{GRAND}\xspace}

\usepackage{newfloat}
\usepackage{listings}
\DeclareCaptionStyle{ruled}{labelfont=normalfont,labelsep=colon,strut=off} 
\floatstyle{ruled}
\newfloat{listing}{tb}{lst}{}
\floatname{listing}{Listing}

\usepackage{booktabs}

\title{GRAND: Reframing and Mitigating Domain Shift from a Role-and-Normality Perspective for Generalist Graph Anomaly Detection}
\author{
    Haoran Dan\textsuperscript{\rm 1}\equalcontrib,
    Junjun Pan\textsuperscript{\rm 2}\equalcontrib,
    Yue Tan\textsuperscript{\rm 2},
    Min Li\textsuperscript{\rm 1},
    Enguang Zuo\textsuperscript{\rm 3}\corresponding,
    Yixin Liu\textsuperscript{\rm 2}\corresponding
}
\affiliations{
    \textsuperscript{\rm 1}School of Computer Science and Technology, Xinjiang University, Urumqi, China\\
    \textsuperscript{\rm 2}School of Information and Communication Technology, Griffith University, Australia\\
    \textsuperscript{\rm 3}School of Intelligence Science and Technology, Xinjiang University, Urumqi, China\\

    dhr999307@stu.xju.edu.cn, junjun.pan@griffithuni.edu.au, \{yue.tan, yixin.liu\}@griffith.edu.au, \{minlee, zeg\}xju.edu.cn
}

\usepackage{bibentry}

\begin{document}

\maketitle

\begin{abstract}
    Generalist Graph Anomaly Detection (GAD) aims to train a single one-for-all detector that can be directly deployed on diverse unseen graphs without dataset-specific retraining or fine-tuning. 
To improve cross-domain generalizability, existing methods primarily characterize domain-level shifts in attributes and structure, while overlooking entity-level shifts that more directly govern anomaly detection. 
To address this limitation, we reframe cross-domain shift from a role-and-normality perspective through two entity-level dimensions: entity role shift and normality manifold shift, which respectively govern the contextual priors and normality references underlying anomaly detection. 
Guided by this perspective, we propose \textbf{G}eneralist GAD with \textbf{R}ole-Prior \textbf{A}nd \textbf{N}ormality-Reference \textbf{D}ebiasing (\textbf{GRAND}), a backbone-agnostic framework that unifies source-domain debiasing and target-domain calibration.
To improve cross-domain generalization, GRAND introduces \textbf{Entity Role-Invariant Learning} and \textbf{Normality Manifold-Invariant Learning} to mitigate role-prior and normality-reference biases in pretrained anomaly knowledge, respectively.
Furthermore, when a few labeled normal nodes are available, \textbf{Few-Shot Domain Shift Calibration} estimates the target-domain normality shift and calibrates the prototype manifold without updating the pretrained model parameters.  
Extensive experiments on eight real-world datasets demonstrate that GRAND not only significantly outperforms competing methods, but also consistently improves the cross-domain generalizability of existing generalist GAD backbones when integrated with them.

\end{abstract}

\section{Introduction}

Graph Anomaly Detection (GAD) aims to identify entities that deviate from predominant patterns in complex networks~\cite{pan2025survey}.  
This capability makes it play a crucial role in numerous practical applications~\cite{ pourhabibi2020fraud, li2022internet}. 
Recently, graph neural network (GNN)-based methods have become the mainstream by combining powerful representation learning with unsupervised objectives~\cite{kipf2017iclr-semi}, such as contrastive learning~\cite{9395172, pan2026explainable} and reconstruction~\cite{ding2019deep}. However, despite their promising performance, conventional GAD methods typically adopt a “one model per dataset” approach~\cite{c12}, requiring a dedicated detector and sufficient training data for each dataset. This incurs substantial training costs and limits deployment on data-scarce real-world graphs~\cite{c12,c25,wang2023survey}.

\begin{figure}[t]
    \centering
    \includegraphics[width=\columnwidth]{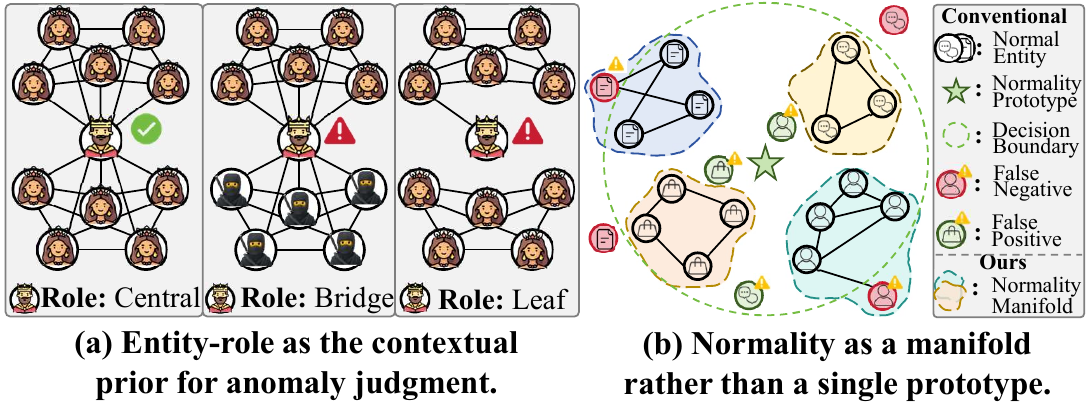} 
    \caption{Conceptual illustration of entity-level role priors and normality representations.}
    \label{fig:1}
\end{figure}

Inspired by recent advances in graph foundation models~\cite{liu2025graph}, generalist GAD introduces a “one-for-all” paradigm that learns generalizable anomaly knowledge from source graphs and directly applies it to unseen domains without retraining or fine-tuning~\cite{c12}. However, graph heterogeneity makes such generalization challenging. Unlike text and images, graphs lack a consistently shared pattern basis across domains, leading to significant cross-domain shifts. In this case, a generalist model should be able to extract domain-generalizable knowledge as well as adapt the knowledge to target-specific distributions. 

To achieve these goals, existing studies primarily model cross-domain shifts along two axes: attributes and structure. Along the attribute axis, feature alignment standardizes feature dimensions and semantics, providing a unified input space for knowledge extraction~\cite{c12}. Along the structural axis, recent methods identify domain-invariant structural signals shared across graphs~\cite{c25}. Together, these strategies enhance cross-domain compatibility and generalization to unseen graphs.

\begin{figure}[t]
    \centering
    \includegraphics[width=\columnwidth]{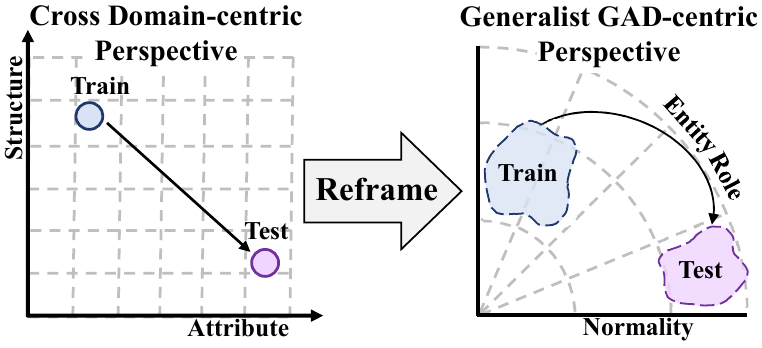}
    \caption{Role-and-normality coordinate system.} 
    \label{fig:two} 
\end{figure}

Although the aforementioned axes effectively capture domain-level pattern shifts, this coordinate system becomes less informative as the analysis moves toward the entity level at which GAD operates. On the one hand, attribute and structural patterns are often treated as two separate sources of domain shift; however, they are tightly coupled when defining the \textbf{role} of an entity. As shown in Figure~\ref{fig:1}~(a), at the entity level, attributes and structure jointly determine the role of a node, which provides the contextual prior for interpreting its expected behavior~\cite{zhuo2025effective}. On the other hand, attributes and structure do not directly determine whether an entity is anomalous; rather, they characterize the pattern of normal entities, which provides the basis for identifying anomalous deviations. This makes the representation of \textbf{normality} central to anomaly detection. However, normality in real-world graphs can rarely be captured by a single prototype. As shown in Figure~\ref{fig:1}~(b), normal entities typically comprise multiple groups with domain-specific semantics, collectively forming a complex normality manifold. Therefore, although effective in describing domain-level pattern shifts, the attribute-structure axes fail to capture shifts in entity-role priors and normality references that directly govern anomaly detection. Consequently, modeling cross-domain shift along the attribute and structure axes overlooks shifts in entity-role priors and normality references that directly govern GAD, limiting both transferable pretraining and few-shot target adaptation in generalist models.

To address these limitations, we reframe cross-domain shift through a \textbf{role-and-normality} perspective tailored to generalist GAD: entity role shift and normality manifold shift. As illustrated in Figure~\ref{fig:two}, 
entity role shift captures changes jointly defined by attributes and structure, which determine how an entity’s behavior should be interpreted in the context. Normality manifold shift, in contrast, captures changes in the reference space against which anomalous deviations are measured. Together, these dimensions establish a new coordinate system that better aligns cross-domain shift modeling with the detection mechanism of generalist GAD.

Building on this reframing, we propose \textbf{G}eneralist GAD with \textbf{R}ole-prior \textbf{A}nd \textbf{N}ormality-reference \textbf{D}ebiasing (\textbf{GRAND}). 
GRAND improves cross-domain generalization by addressing the role-prior and normality-reference biases induced by these shifts, while further supporting efficient target-domain adaptation through bias-free score fusion. 
Along the entity-role dimension, \textbf{Entity Role-Invariant Learning} calibrates role-conditioned contexts to decouple anomaly learning from source-specific role priors. Along the normality-manifold dimension, \textbf{Normality Manifold-Invariant Learning} models normality with multiple prototypes, encouraging the encoder to capture anomalous deviations beyond domain-specific normality semantics. When a few normal nodes are available in the target graph, \textbf{Few-Shot Domain Shift Calibration} estimates the target normality shift and calibrates the prototype manifold without updating the pretrained parameters. As these objectives operate through an auxiliary branch without prescribing the backbone architecture, GRAND can be integrated into existing generalist GAD models to mitigate biases retained during source-domain pretraining. Together, these components enable generalizable anomaly knowledge learning and tuning-free adaptation to unseen graphs. In summary, our contributions are as follows:

\begin{itemize}[leftmargin=*]
\item \textbf{New Perspective.} To better fulfill the goals of generalist GAD, we establish a role-and-normality perspective to provide a generalist GAD centric basis for generalizable knowledge learning and target-domain adaptation.

\item \textbf{Novel Method.} Guided by this perspective, we propose {GRAND}, a backbone-agnostic framework that not only enhances the generalizability of the pretrained backbone, but also enables efficient few-shot adaptation. 

\item \textbf{Extensive Experiments.} Experiments on 8 datasets show that GRAND consistently improves AUROC and AUPRC for cross-domain generalization. Its plug-and-play integration with existing generalist GAD methods further demonstrates the generalizability of the proposed framework.
\end{itemize}

\section{Related Work}
\noindent\textbf{Graph anomaly detection (GAD)} aims to identify nodes that deviate from normal patterns in a graph~\citep{c13,c14,c15}. Existing research can be broadly categorized into two types based on their settings. Supervised GAD treats anomaly detection as a node classification task guided by annotations~\citep{c16,c13,c17,c18}, while unsupervised GAD reduces the annotation cost by employing various unsupervised learning techniques, including data reconstruction~\citep{ding2019deep}, contrastive learning~\citep{9395172,pan2023prem,pan2025survey}, and other auxiliary objectives~\citep{c20,c21, c22}. Although these methods can effectively spot anomalous nodes under conventional situations, they typically assume that the training and test data follow the same distribution, limiting their generalizability across domains~\cite{c12}. Consequently, when domain shift exists, these methods typically require retraining from scratch or dedicated adaptation techniques~\cite{pan2026correcting}, which limits their application. While recent Cross-domain GAD works like COMMANDER and NSReg \cite{9556511, wang2025openset} explore this problem via adversarial alignment or structural regularization, they do not explicitly target previously unseen graph domains.

\noindent\textbf{Generalist GAD} aims to build a "one-for-all" GAD model that can be directly applied to unseen graphs without dataset-specific retraining or fine-tuning~\cite{c12}. To achieve this goal, it must learn generalizable anomaly detection knowledge from training graphs and effectively adapt it to unseen test graphs. Pioneering this paradigm, ARC~\citep{c12} introduced the one-for-all Generalist GAD setting and developed an in-context learning framework that aligns heterogeneous node features.   Building on this foundation, UNPrompt~\citep{c23} advanced Generalist GAD toward zero-shot generalization by introducing unified neighborhood prompts. AnomalyGFM~\citep{c24} further introduced graph-agnostic normal and anomalous prototypes for zero-shot and few-shot detection. Recently, IA-GGAD~\citep{c25} explicitly characterized cross-domain discrepancies as feature-space and graph-structure shifts, and addressed them through invariant feature learning and structure-insensitive affinity modeling, respectively. Despite their progress, existing methods address cross-domain shift at the dataset level but overlook the entity-level shift at which GAD operates. This mismatch limits both generalizable knowledge learning during pretraining and adaptation to unseen graphs. To address it, we reframe cross-domain shift into a role-and-normality perspective to better characterize and bridge the anomaly knowledge gap between source and target graphs.

\section{Preliminary}
\noindent\textbf{Notations.} We define a graph as $\mathcal{G}=(\mathcal{V}, \mathcal{E},\mathbf{X})$, where $\mathcal{V}=\{v_1,...,v_N\}$ is a set containing $N$ nodes, $\mathcal{E}$ is the set of edges, which also can be represented by an adjacency matrix  $\mathbf{A} \in \{ 0, 1\} ^{N\times N}$, where  $\mathbf{A}_{ij}=1$ indicates that there is an edge between nodes $v_i$ and $v_j$. $\mathbf{X}\in\mathbb{R}^{N\times d}=\{\mathbf{x}_1,...,\mathbf{x}_N\}$ is the node attributes, where each node $v_i$ is associated with a $d$-dimensional node attributes vector $\mathbf{x}_i$. 

\noindent\textbf{Graph Anomaly Detection (GAD)} aims to identify abnormal nodes that deviate from the majority of normal patterns within a given attributed graph $\mathcal{G}$. The goal is to learn an anomaly scoring function $f: \mathcal{V} \rightarrow \mathbb{R}$ that assigns higher scores to anomalous nodes than to normal ones. 

\noindent\textbf{Generalist GAD} aims to develop a unified model $\mathcal{M}$ with strong cross-domain generalization capabilities. After being trained on a diverse set of source-domain datasets $\mathcal{T}_{train} = \{\mathcal{G}_{s}^{(1)}, \mathcal{G}_{s}^{(2)}, ..., \mathcal{G}_{s}^{(M)}\}$, it is directly applied to a series of unseen target graph datasets $\mathcal{T}_{test} = \{\mathcal{G}_{t}^{(1)}, \mathcal{G}_{t}^{(2)}, ..., \mathcal{G}_{t}^{(T)}\}$, without finetuning or retraining. Notably, these graphs typically have different feature dimensionality and meanings, making generalist GAD challenging. 

To handle the problem, a general backbone of generalist GAD methods typically consists of \ding{182}~feature alignment to unify feature semantics and dimensionality, \ding{183}~shared representation extraction, and \ding{184}~generalizable anomaly scoring:

\begin{equation}
 \widehat{\mathbf{X}} = \operatorname{Aligner}( \widehat{\mathbf{X}},\mathcal{G}),  \mathbf{s} = \operatorname{Detector}\left(\operatorname{Encoder}_{\theta} \left(\widehat{\mathbf{X}},\mathcal{G}\right) \right),
\end{equation}

In our setting, we follow ARC~\cite{c12} and adopt the normal few-shot setting at inference, where only a small subset of normal nodes is available for training-free adaptation. Although this backbone establishes the architecture for generalist GAD, its pretrained anomaly knowledge may remain biased because generalizable cues are entangled with domain-specific patterns during training.

\noindent\textbf{Biases in Pretrained Anomaly Knowledge. } In this subsection, we analyze how entity-level biases are introduced during training. Formally, let $v$ denote a node from the training graphs. To perform anomaly detection, the scoring function typically considers not only its attributes $\mathbf{x}_v$ but also its graph context, such as its neighborhood subgraph. We denote such context as $\mathcal{C}_v$. Hence, the anomaly score of $v$ can be interpreted as the probability that $v$ is anomalous: 
\begin{equation}
s_v \propto P_{\theta}(1 \mid \mathcal{C}_v)
= \operatorname{Detector}\left(\operatorname{Encoder}_{\theta} \left(\widehat{\mathbf{X}},\mathcal{G}\right) \right), 
\end{equation}
\noindent where $f_{\theta}$ denotes the encoder parameterized by $\theta$ and $d$ denotes the anomaly detector. Without loss of generality, we assume all trainable parameters are contained in $\theta$, making $d$ parameter-free. The encoder parameters are therefore estimated from the training nodes as:

\begin{equation}
\arg\max_{\theta}
\sum_{v \in \mathcal{V}^{\text{train}}}
\log P_{\theta}(y_v \mid \mathcal{C}_v).
\end{equation}

Although this estimation is optimal under the i.i.d. assumption, the assumption rarely holds in generalist GAD, where source and target graphs may follow different distributions. At the entity level, the observed context $\mathcal{C}_v$ contains both domain-general anomaly cues and source-specific contextual bias, denoted as $(\mathcal{K}_v,\mathcal{B}_v^\text{train})$, respectively. Consequently, the parameters learned from the source graphs are more precisely characterized as:

\begin{equation}
\arg\max_{\theta}
\sum_{v \in \mathcal{V}^{\text{train}}}
\log P_{\theta}
\left(
y_v
\mid
\mathcal{K}_v,
\mathcal{B}_v^{\text{train}}
\right).
\end{equation}

\noindent Since $\mathcal{B}_v^{\text{train}}$ may be discriminative within the source graphs, source-domain pretraining can encode its correlations with abnormality into $\hat{\theta}^{\text{train}}$. Consequently, the learned anomaly knowledge captures not only transferable cues, but also source-specific shortcuts~\cite{wang2026temporal}. When the contextual factors change in unseen graphs, these shortcuts may no longer hold, thereby degrading anomaly detection performance. In practice,  $\mathcal{B}_v^{\text{train}}$ can be traced to shifts in entity-role and normality-manifold dependencies (additional theory analysis is included in Appendix~\ref{app:A}).  
This issue is especially critical in generalist GAD, where source-specific dependencies cannot be corrected through target-domain tuning and occupy capacity needed for transferable anomaly knowledge. 

A generalist GAD detector should therefore learn parameters determined primarily by $\mathcal{K}_v$, rather than by the source-specific component $\mathcal{B}_v^{\text{train}}$:
\begin{equation}
P_{\theta}
\left(
y_v
\mid
\mathcal{K}_v,
\mathcal{B}_v
\right)
\approx
P_{\theta}
\left(
y_v
\mid
\mathcal{K}_v
\right).
\end{equation}

\section{Methodology}
\begin{figure*}[t]
    \centering
    \includegraphics[width=1\textwidth]{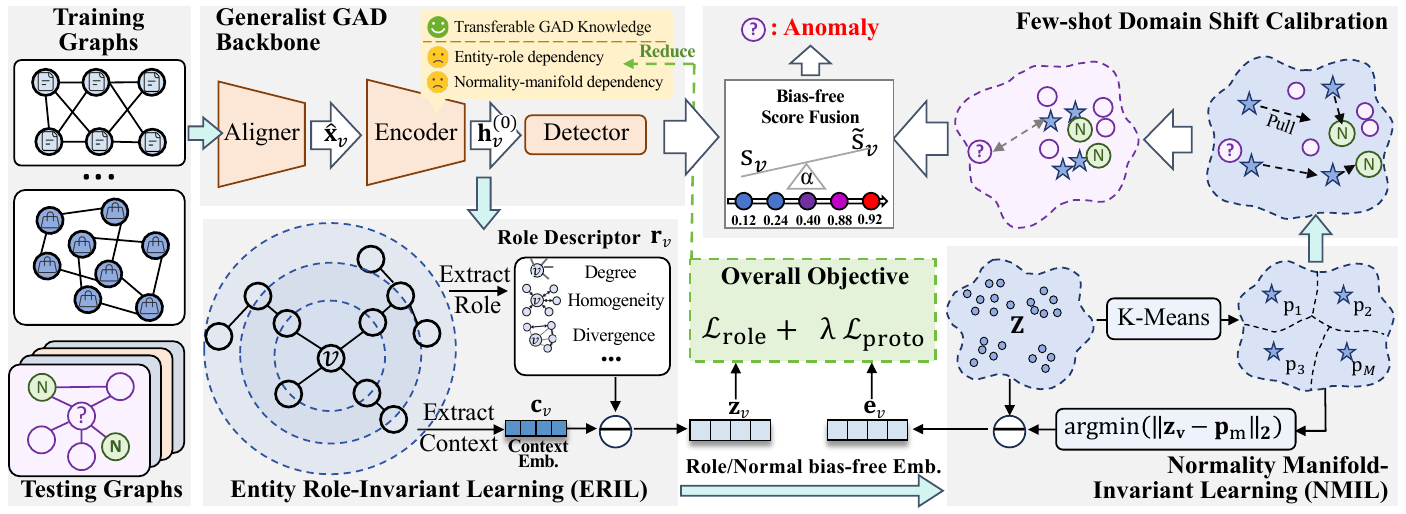}
    \caption{The overall pipeline of \ourmethod. \ourmethod enhances the generalizability of backbone with \textbf{Entity Role-Invariant Learning (ERIL)} and \textbf{Normality Manifold-Invariant Learning (NMIL)}, which mitigate source-specific role-prior and normality-reference biases in anomaly detection knowledge, respectively. At inference time, we further introduce \textbf{Few-shot Domain Shift Calibration}, which calibrates the normality reference with few-shot supervision when available. The final anomaly score is obtained by balancing generalizable knowledge learned from the source domains with target-specific insights.}
    \label{fig:2}
\end{figure*}

In this section, we introduce \ourmethod, a generalist GAD framework that aims to enhance the generalization and adaptation capability of generalist GAD models. As illustrated in Fig.~\ref{fig:2}, \ourmethod first performs \textbf{Entity Role-Invariant Learning (ERIL)} and \textbf{Normality Manifold-Invariant Learning (NMIL)} to mitigate role-prior and normality-reference biases in pretrained anomaly knowledge. Moreover, we enhance target-domain adaptation through \textbf{Few-Shot Domain Shift Calibration}.

\subsection{Entity Role-Invariant Learning (ERIL)}

As illustrated in Figure~\ref{fig:1}, node attributes and graph structure jointly determine the role of a node, which provides an essential contextual prior for interpreting whether its behavior is anomalous. However, as discussed in the preliminary section, conventional learning objectives may fail to explicitly account for such role context. Consequently, the learned anomaly detection knowledge can become biased toward the role distribution observed in the training graphs, limiting its generalizability to unseen domains with different role priors. To mitigate this bias, we introduce ERIL to reduce the dependence of anomaly detection knowledge on source-specific role priors.

Specifically, we first construct a multi-scale context embedding by propagating node embeddings over different receptive fields: 

\begin{equation}\mathbf{c}_v=\mathbf{h}_v^{(1)}\oplus\cdots\oplus\mathbf{h}_v^{(K)}, \end{equation}
where $\oplus$ denotes vector concatenation, $\mathbf{h}_v^{(0)}$ is the embedding generated by backbone encoder, and $[\mathbf{h}^{(k)}_1, ..., \mathbf{h}^{(k)}_N]=D^{-\frac{1}{2}}AD^{-\frac{1}{2}}[\mathbf{h}^{(k-1)}_1, ..., \mathbf{h}^{(k-1)}_N]$, $k=1,...,K$. By aggregating representations under progressively broader receptive fields, we can obtain a comprehensive understanding of the local context~\cite{wang2026comgrl}, thereby helping us identify role-introduced bias. To explicitly estimate that, we then construct the role descriptor $\mathbf{r}_v$. 
Since an entity role is jointly defined by complicated coupled attributes and structural interactions, we characterize it using a set of statistics:

\noindent\textbf{Local Network Density.} The connectivity of a node reflects its structural prominence within the local graph. Nodes with high degrees are more likely to serve as hubs or central entities that interact with a broad neighborhood, whereas low-degree nodes tend to occupy peripheral or sparsely connected roles. We therefore use the logarithmic degree to characterize this density-related role:
\begin{equation}
\phi_{\text{deg}}(v)=\log(1+d_v).
\end{equation}

\noindent\textbf{Local Topological Homogeneity.} The role of a node is also determined by how well its attributes agree with those of its structurally connected neighbors. A high level of neighborhood similarity indicates that the node follows the predominant semantics of its local community and therefore occupies a locally consistent role. In contrast, low similarity suggests that the node lies across heterogeneous groups or plays a boundary-like role connecting semantically different neighborhoods. We characterize this property by estimating the cosine similarity between neighborhoods: 
\begin{equation}
\phi_{\text{hom}}(v)
=
\frac{1}{\max(d_v,1)}
\sum_{u\in\mathcal{N}(v)}
\frac{\widehat{\mathbf{x}}_v^{\top}\widehat{\mathbf{x}}_u}
{\|\widehat{\mathbf{x}}_v\|_2\|\widehat{\mathbf{x}}_u\|_2}.
\end{equation}

\noindent\textbf{Local Property Divergence.} While cosine similarity captures whether a node and its neighbors exhibit consistent attribute directions, it does not reflect the magnitude of their attribute differences. Such magnitude-level discrepancy further reveals the semantic distinctiveness of a node within its local context. A small divergence indicates that the node shares similar properties with its neighbors and occupies a representative role within the local group. In contrast, a large divergence suggests a locally distinctive role whose properties deviate substantially from those of adjacent entities. We quantify this role characteristic as: 

\begin{equation}
\phi_{\text{diff}}(v)
\frac{1}{\max(d_v,1)}
\sum_{u\in\mathcal{N}(v)}
\|
\widehat{\mathbf{x}}_v-\widehat{\mathbf{x}}_u
\|_2^2.
\end{equation}

\noindent\textbf{Dynamic Norms of Multi-Hop Propagation.} The role of a node also depends on how its representation responds as the receptive field expands. Nodes deeply embedded in a coherent local community tend to exhibit stable and gradual changes during propagation, whereas bridge nodes, boundary nodes, or nodes exposed to heterogeneous neighborhoods may undergo stronger or less stable representation shifts. To capture this cross-scale role property, we calculate the cumulative residual norm and the step-gain norm: 
\begin{equation}
\small
\phi_\text{res}^{(k)}(v)=\|\mathbf{h}_v^{(k)}-\mathbf{h}_v^{(0)}\|_2,\quad\phi_\text{gain}^{(k)}(v)=\|\mathbf{h}_v^{(k)}-\mathbf{h}_v^{(k-1)}\|_2,
\end{equation} 
where $k={1,\ldots,K}$. 
We then consolidate the above statistics into a role-statistic vector $\boldsymbol{\phi}_v$ and apply graph-wise Z-score normalization to align their scales. Based on the normalized statistics, the role descriptor is obtained as:
\begin{equation}
\mathbf{r}_v=
\operatorname{MLP}
\left(
\boldsymbol{\phi}_v
\right),
\end{equation}
where $\operatorname{MLP}(\cdot)$ projects them into the same dimensional space as the context embedding.

We subsequently remove the estimated role bias from the contextual representation to obtain the role-bias-free context embedding, \(\mathbf{z}_v = \mathbf{c}_v - \mathbf{r}_v\). We then calibrate the generalist GAD encoder by minimizing the correlation between the calibrated context and the role representations, thereby encouraging role invariance:
\begin{equation}
\mathcal{L}_{\mathrm{role}} = \frac{1}{d_z d_r} \left\| \operatorname{Corr}_{\mathcal{N}^+}(\mathbf{Z}, \mathbf{R}) \right\|_F^2
\end{equation}
where \(\operatorname{Corr}\) denotes the correlation, and \(d_z\) and \(d_r\) are the dimensions of \(\mathbf{Z}\) and \(\mathbf{R}\), respectively. By optimizing \(\mathcal{L}_{\mathrm{role}}\) exclusively on normal nodes, we ensure the embedding is refined toward role-independent knowledge without smoothing out anomaly signals, thereby enhancing the generalizability of the backbone.

\subsection{Normality Manifold-Invariant Learning (NMIL)}
After mitigating role-prior bias, we further address the normality-reference bias retained in pretrained anomaly knowledge. In real-world graphs, normality is typically composed of multiple semantic groups rather than a single compact cluster~\cite{zhao2026hybrid}. Consequently, anomaly knowledge learned from source graphs may become dependent on their specific normality composition and fail to generalize when the normality manifold shifts across domains~\cite{ijcai2025p413}. To obtain a reliable approximation of the source-domain normality manifold, we first apply the K-Means algorithm to the normal training nodes and obtain $M$ normal prototypes $\mathcal{P}=\{\mathbf{p}_1,...,\mathbf{p}_M\}$. 

Compared with one-class modeling based on a single center, these prototypes represent multiple modes of normal behavior and therefore provide a more accurate approximation of the normality manifold. Based on it, we then optimize the following prototype-based objective $\mathcal{L}_\text{proto}$ to encourage the model to learn normality-manifold-invariant knowledge:
\begin{equation}
\begin{split}
\mathcal{L}_\text{proto} &= \frac{1}{|\mathcal{N}^+|}\sum_{v\in\mathcal{N}^+}\min_{\mathbf{p}_m\in \mathcal{P}}\|\mathbf{e}_v\|_2 \\
&\quad + \frac{1}{|\mathcal{N}^-|}\sum_{v\in\mathcal{N}^-}\max\left(0,\gamma-\min_{\mathbf{p}_m\in\mathcal{P}}\|\mathbf{e}_v\|_2\right), 
\end{split}
\end{equation}
where $\mathbf{e}_v=\mathbf{z}_v-\mathbf{p}_m$ is the normal-bias-free context embedding, $\gamma$ is a predefined margin to encourage the optimization to focus on hard anomalies, and $\mathcal{N}^+$ and $\mathcal{N}^-$ represent the sets of normal and abnormal nodes, respectively. 
By optimizing this objective, the encoder is refined to distinguish anomalous deviations from multiple normal modes rather than relying on the source-specific semantics of a particular normality manifold. This reduces normality-reference bias in pretrained anomaly knowledge and improves its generalization under normality manifold shift.

\subsection{Few-Shot Domain Shift Calibration}

The preceding learning objectives reduce role-prior and normality-reference biases in pretrained anomaly knowledge, thereby improving its generalization to unseen graphs. Nevertheless, these objectives cannot account for the target-specific normality manifold in an unseen graph. In practice, however, a few labeled normal nodes may be available in the target graph~\cite{wang2024large}. We hence use this limited supervision to estimate the normality manifold shift and calibrate the source-domain manifold without updating the pretrained model.

Specifically, let $\mathcal{S}$ denote the set of normal support nodes in the target graph. We first estimate the target normality center using their role-bias-reduced representations:  $\mathbf{p}_\text{target}=\frac1{|S|}\Sigma_{v\in S}z_v$. Because $\mathbf{z}_v$ has been calibrated against source-specific role priors, it provides a more reliable basis for estimating the target normality reference without excessive interference from entity role shift. We then compute a normalized matching weight $w_k$ for each source-domain prototype $\mathbf{p}_k$ according to its similarity to $\mathbf{p}_{\text{target}}$. Based on these weights, the corresponding source normality center is obtained as $\mathbf{p}_\text{prior}=\sum_{k=1}^Kw_k\mathbf{p}_k$. The manifold center offset is defined as $\Delta p=\mathbf{p}_\text{target}-\mathbf{p}_\text{prior}$. We then calibrate each domain prototype by:
\begin{equation}
\tilde{\mathbf{p}}_k=\mathbf{p}_k+\beta\Delta \mathbf{p},
\end{equation}
where $\beta$ controls the calibration magnitude. This translation shifts the source normality manifold toward the target-domain normality reference while preserving its manifold structure.

Based on the calibrated manifold, we compute the bias-free anomaly score of node $v$ as: 
\begin{equation}
\tilde{s}_v=\min_k\|\mathbf{z}_v-\tilde{\mathbf{c}}_k\|_2. 
\end{equation}  
This score measures anomalous deviation against the calibrated target normality reference and therefore complements the generalizable anomaly score produced by the pretrained backbone. We obtain the final anomaly score through bias-free score fusion:
\begin{equation}
\label{finalscore}
\mathcal{S}(v)=\alpha\operatorname{Norm}\left(s_v\right)+(1-\alpha)\operatorname{Norm}\left(\tilde{s}_v\right), 
\end{equation}
where $\alpha$ balances the generalizable anomaly knowledge learned from the source graphs and the target-specific normality reference inferred from few-shot supervision. As the calibration updates only the prototype locations while keeping the pretrained model parameters fixed, it enables target-domain adaptation without retraining or finetuning.

\definecolor{bestred}{HTML}{C88A00}
\definecolor{secondgreen}{HTML}{7F8C9A}
\definecolor{thirdblue}{HTML}{B5663A}

\newcommand{\best}[1]{\textbf{\textcolor{bestred}{#1}}}
\newcommand{\second}[1]{\textbf{\textcolor{secondgreen}{#1}}}
\newcommand{\third}[1]{\textbf{\textcolor{thirdblue}{#1}}}

\begin{table*}[t]
\centering
\setlength{\tabcolsep}{4pt}
\renewcommand{\arraystretch}{1.05}
\resizebox{\textwidth}{!}{%
\begin{tabular}{l|cccccccc|c}
\toprule
\textbf{Method} & \textbf{ACM} & \textbf{Facebook} & \textbf{Amazon} & \textbf{Cora} & \textbf{CiteSeer} & \textbf{BlogCatalog} & \textbf{Reddit} & \textbf{Weibo} & \textbf{Rank} \\ \midrule
\multicolumn{10}{c}{\textbf{GAD Methods~}} \\ \midrule
GCN~(2017)       & 60.49 $\pm$ 9.65 & 29.51 $\pm$ 4.86 & 46.63 $\pm$ 3.47 & 59.64 $\pm$ 8.30 & 60.27 $\pm$ 8.11 & 56.19 $\pm$ 6.39 & 50.43 $\pm$ 4.41 & 76.64 $\pm$ 17.69 & 11.00 \\
GAT~(2018)       & 48.79 $\pm$ 2.73 & 51.88 $\pm$ 2.16 & 50.52 $\pm$ 17.22 & 50.06 $\pm$ 2.65 & 51.59 $\pm$ 3.49 & 50.40 $\pm$ 2.80 & 51.78 $\pm$ 4.04 & 53.06 $\pm$ 7.48 & 12.75 \\
DOMINANT~(2019)  & 70.08 $\pm$ 2.34 & 51.01 $\pm$ 0.78 & 48.94 $\pm$ 2.69 & 66.53 $\pm$ 1.15 & 69.47 $\pm$ 2.02 & 74.25 $\pm$ 0.65 & 50.05 $\pm$ 4.92 & \second{92.88 $\pm$ 0.32} & 7.75 \\
BGNN~(2021)      & 44.00 $\pm$ 13.69 & 54.74 $\pm$ 25.29 & 52.26 $\pm$ 3.31 & 42.45 $\pm$ 11.57 & 42.32 $\pm$ 11.82 & 47.67 $\pm$ 8.52 & 50.27 $\pm$ 3.84 & 32.75 $\pm$ 35.35 & 14.63 \\
BWGNN~(2022)     & 67.59 $\pm$ 0.70 & 45.84 $\pm$ 4.97 & 55.26 $\pm$ 16.95 & 54.06 $\pm$ 3.27 & 52.61 $\pm$ 2.88 & 56.34 $\pm$ 1.21 & 48.97 $\pm$ 5.74 & 53.38 $\pm$ 1.61 & 11.31 \\
GHRN~(2023)      & 55.65 $\pm$ 6.37 & 44.81 $\pm$ 8.06 & 49.48 $\pm$ 17.13 & 59.89 $\pm$ 6.57 & 56.04 $\pm$ 9.19 & 57.64 $\pm$ 3.48 & 46.22 $\pm$ 2.33 & 51.87 $\pm$ 14.18 & 12.00 \\
CoLA~(2021)      & 66.85 $\pm$ 4.43 & 12.99 $\pm$ 11.68 & 47.40 $\pm$ 7.97 & 63.29 $\pm$ 8.88 & 62.84 $\pm$ 9.52 & 50.04 $\pm$ 3.25 & 52.81 $\pm$ 6.69 & 16.27 $\pm$ 5.64 & 12.00 \\
HCM-A~(2022)     & 53.70 $\pm$ 4.64 & 35.44 $\pm$ 13.97 & 43.99 $\pm$ 0.72 & 54.28 $\pm$ 4.73 & 48.12 $\pm$ 6.80 & 55.31 $\pm$ 0.57 & 48.79 $\pm$ 2.75 & 65.52 $\pm$ 12.58 & 13.88 \\
TAM~(2023)       & 74.43 $\pm$ 1.59 & 65.88 $\pm$ 6.66 & 56.06 $\pm$ 2.19 & 62.02 $\pm$ 2.39 & 72.27 $\pm$ 0.83 & 49.86 $\pm$ 0.73 & 55.43 $\pm$ 0.33 & 71.54 $\pm$ 0.18 & 6.63 \\
CAGAD~(2024)     & 39.80 $\pm$ 9.91 & 45.84 $\pm$ 4.97 & 46.06 $\pm$ 0.75 & 50.11 $\pm$ 3.41 & 40.13 $\pm$ 5.41 & 49.84 $\pm$ 12.37 & 54.57 $\pm$ 3.89 & 58.99 $\pm$ 3.42 & 14.44 \\
S-GAD~(2024)     & 37.47 $\pm$ 2.68 & 55.89 $\pm$ 8.99 & 53.11 $\pm$ 4.92 & 39.44 $\pm$ 5.41 & 38.18 $\pm$ 4.21 & 50.70 $\pm$ 7.34 & 55.39 $\pm$ 0.44 & 65.73 $\pm$ 3.35 & 12.38 \\
SmoothGNN~(2025) & 49.02 $\pm$ 7.37 & 48.81 $\pm$ 6.05 & 51.77 $\pm$ 26.49 & 51.52 $\pm$ 5.39 & 49.61 $\pm$ 5.80 & 49.51 $\pm$ 5.86 & 51.13 $\pm$ 2.76 & 37.14 $\pm$ 21.32 & 13.75 \\
GCTAM~(2025)     & \third{81.21 $\pm$ 0.13} & \third{69.57 $\pm$ 1.41} & 55.74 $\pm$ 0.60 & 58.78 $\pm$ 2.17 & 70.31 $\pm$ 1.77 & 67.60 $\pm$ 0.77 & 59.32 $\pm$ 0.73 & 70.61 $\pm$ 0.10 & 5.63 \\ \midrule
\multicolumn{10}{c}{\textbf{Generalist GAD Methods~}} \\ \midrule
UNPrompt~(2025)  & 69.91 $\pm$ 1.28 & 55.27 $\pm$ 6.90 & 56.02 $\pm$ 11.69 & 54.31 $\pm$ 1.50 & 49.80 $\pm$ 3.12 & 68.36 $\pm$ 0.40 & 59.18 $\pm$ 1.44 & 45.56 $\pm$ 3.75 & 8.75 \\
AnomalyGFM~(2025)& 60.79 $\pm$ 1.48 & 58.64 $\pm$ 7.14 & 60.65 $\pm$ 9.07 & 54.17 $\pm$ 3.08 & 54.71 $\pm$ 2.30 & 57.77 $\pm$ 3.31 & 59.99 $\pm$ 1.69 & 69.48 $\pm$ 11.11 & 7.63 \\
ARC~(2024)       & 79.88 $\pm$ 0.28 & 67.56 $\pm$ 1.60 & \third{80.67 $\pm$ 1.81} & \third{87.45 $\pm$ 0.74} & \third{90.95 $\pm$ 0.59} & \third{74.76 $\pm$ 0.06} & \third{60.04 $\pm$ 0.69} & 88.85 $\pm$ 0.14 & \third{3.38} \\ 
IA-GGAD~(2025)   & \second{93.49 $\pm$ 0.57} & \second{80.03 $\pm$ 1.09} & \second{83.78 $\pm$ 2.76} & \second{88.68 $\pm$ 0.53} & \second{91.83 $\pm$ 0.43} & \best{75.28 $\pm$ 0.21} & \second{60.29 $\pm$ 1.91} & \third{91.18 $\pm$ 0.22} & \second{2.00} \\ \midrule
\textbf{GRAND~(ours)} & \best{94.87 $\pm$ 0.71} & \best{81.75 $\pm$ 4.13} & \best{85.00 $\pm$ 2.74} & \best{92.76 $\pm$ 0.46} & \best{95.44 $\pm$ 0.31} & \second{75.02 $\pm$ 0.18} & \best{60.54 $\pm$ 1.12} & \best{93.49 $\pm$ 0.09} & \best{1.13} \\
\bottomrule
\end{tabular}%
}
\caption{Comparison of AUROC ~(\%) across models. The best, second-best, and third-best models are highlighted in \best{gold}, \second{silver}, and \third{bronze}, respectively. “Rank” indicates the average rank across eight datasets.  }

\label{tab:1}
\end{table*}

\subsection{Overall Training Pipeline}

We first train the generalist GAD backbone on the source graphs following its original training procedure, and further refine its anomaly knowledge using: 
\begin{equation}
\mathcal{L}_{\text{total}}
=
\mathcal{L}_{\text{role}}
+
\lambda
\mathcal{L}_{\text{proto}},
\end{equation}
where $\lambda$ is a trade-off parameter. Optimizing $\mathcal{L}_{\text{total}}$ mitigates the role-prior and normality-reference biases retained from source-domain pretraining, encouraging the encoder to capture generalizable anomaly knowledge. During inference, the pretrained model parameters remain fixed. When few-shot supervision is available, they are used only to estimate the normality manifold shift and calibrate the source prototypes. The final anomaly score is then obtained by Equation~\ref{finalscore}. Together, these stages combine source-domain debiasing with lightweight target-domain calibration for generalization to unseen graphs. The complete algorithm and complexity analysis are provided in Appendices~\ref{app:C.1} and~\ref{app:C.2}, respectively.

\section{Experiments}

\subsection{Experimental Setting}

\noindent\textbf{Datasets.} Following the evaluation protocol of ARC \citep{c12}, we use PubMed, Flickr, Questions, YelpChi as training graphs, while evaluate on  Cora, CiteSeer, ACM, BlogCatalog, Facebook, Weibo, Reddit, and Amazon.  This evaluation protocol ensures the diversity of graph domains, and comprehensively covers both synthetically generated and real-world anomalies \citep{c26, 9395172, c21}. Details are included in Appendix~\ref{app:D.1}.

\noindent\textbf{Baselines.} We compare~\ourmethod with 17 baselines, including \ding{182}~Supervised GAD: GCN \citep{kipf2017iclr-semi}, GAT \citep{c27}, BGNN \citep{c16}, BWGNN \citep{c13}, GHRN \citep{c17}, CAGAD \citep{c18} and S-GAD \citep{c19}; \ding{183}~Unsupervised GAD: CoLA \citep{9395172}, DOMINANT \citep{ding2019deep}, HCM-A \citep{c20}, TAM \citep{c21}, GCTAM \citep{c22}, and SmoothGNN \citep{c28}. \ding{184}~Generalist GAD: UNPrompt \citep{c23}, AnomalyGFM \citep{c24}, ARC \citep{c12}, and IA-GGAD \citep{c25}. Please refer to Appendix~\ref{app:D.2} for details of baselines.

\noindent\textbf{Evaluation and Implementations.} We report the mean and standard deviation of AUROC and AUPRC over 5 runs.  All methods were trained on the training graphs and subsequently evaluated on each target graph without finetuning. For non-generalist methods, input dimensions were unified before the input layer~\cite{c12}. Optimal hyperparameters were determined through random search on the training set and remained fixed during testing. The parameter settings and tuning procedures, together with the backbone used as the default instantiation of our method in the main experiments, are detailed in Appendices~\ref{app:D.3} and~\ref{app:B}.

\subsection{Experimental Results and Analysis}

\noindent\textbf{Performance Comparison.} Table~\ref{tab:1} presents the AUROC results of \ourmethod and the competing baselines, while the corresponding AUPRC results are reported in Appendix~\ref{app:E.1}. We found that: 
\ding{182}~With our backbone,~\ourmethod achieves the best performance on seven datasets and ranks second on BlogCatalog. In particular, it outperforms the strongest baselines by 4.08\% on Cora and 3.61\% on CiteSeer, demonstrating both the effectiveness and performance ceiling of \ourmethod for generalist GAD; \ding{183}~Under the generalist GAD setting, supervised GAD methods often yield AUROC scores close to random guessing, while conventional unsupervised methods remain competitive, as their underlying homophily assumption holds across domains; 
\ding{184}~Although existing Generalist GAD methods generally outperform traditional GAD baselines, their performance is constrained by coarse-grained modeling of domain shifts. In contrast, \ourmethod adopts a role-and-normality perspective that more precisely captures entity-level domain shifts central to Generalist GAD.

\begin{table}[t]
\centering
\resizebox{\columnwidth}{!}{
\begin{tabular}{l|cccccc}
\toprule
\multirow{2}{*}{Datasets} & \multicolumn{2}{c}{w/o ERIL} & \multicolumn{2}{c}{w/o NMIL} & \multicolumn{2}{c}{GRAND} \\ 
\cmidrule(lr){2-3} \cmidrule(lr){4-5} \cmidrule(lr){6-7}
 & AUROC & AUPRC & AUROC & AUPRC & AUROC & AUPRC \\ 
\midrule
Cora        & 91.94 & 59.48 & 90.82 & 61.24 & \best{\textbf{92.76}} & \best{\textbf{61.82}} \\
CiteSeer    & 92.64 & 63.74 & 93.23 & 62.52 & \best{\textbf{95.44}} & \best{\textbf{64.69}} \\
ACM         & 89.26 & 47.38 & 94.64 & 58.63 & \best{\textbf{94.87}} & \best{\textbf{59.28}} \\
BlogCatalog & 74.11 & 38.86 & 74.04 & 36.74 & \best{\textbf{75.02}} & \best{\textbf{39.12}} \\
Facebook    & 80.81 & 12.81 & 78.48 & 11.79 & \best{\textbf{81.75}} & \best{\textbf{14.76}} \\
Reddit      & 58.41 &  4.99 & 57.36 &  5.15 & \best{\textbf{60.54}} & \best{\textbf{5.65}} \\
Weibo       & 92.52 & 68.12 & 90.19 & 67.45 & \best{\textbf{93.49}} & \best{\textbf{70.15}} \\
Amazon      & 84.55 & 51.11 & 84.32 & 52.31 & \best{\textbf{85.00}} & \best{\textbf{52.79}} \\ 
\bottomrule
\end{tabular}%
}
\caption{Ablation studies on the ERIL and NMIL modules; results are expressed as AUROC and AUPRC (\%).} 
\label{tab:ablation_compact}
\end{table}

\noindent\textbf{Ablation Study.} To investigate the contributions of each component, we constructed two variants by removing the Entity Role-Invariant Learning and the Normality Manifold-Invariant Learning, respectively. We further study the Few-shot Domain Shift Calibration in Appendix~\ref{app:E.4}. 
As shown in Table~\ref{tab:ablation_compact}, \ding{182}~Removing ERIL substantially degrades performance, especially on ACM and Reddit. This result indicates that generalist GAD models are vulnerable to entity role shift and validates the effectiveness of ERIL in refining role-invariant representations that remain robust across domains;
\ding{183}~Removing NMIL also consistently degrades performance, suggesting that the normality manifold learned from source graphs cannot directly provide a reliable reference for anomaly detection in unseen domains. By modeling normality with multiple prototypes and encouraging invariant deviation patterns, NMIL reduces dependence on source-specific normality semantics;
\ding{184}~The complete~\ourmethod framework consistently achieves the best performance across all datasets, highlighting the complementary roles of ERIL and NMIL and the importance of jointly addressing entity role shift and normality manifold shift for effective generalist GAD. 
See Appendix~\ref{app:E.AE} for the complete ablation study.

\begin{figure}[t]
    \centering
    \newcommand{\figheight}{3.4cm}

    \begin{subfigure}[b]{0.48\columnwidth}
        \centering
        \includegraphics[width=\textwidth]{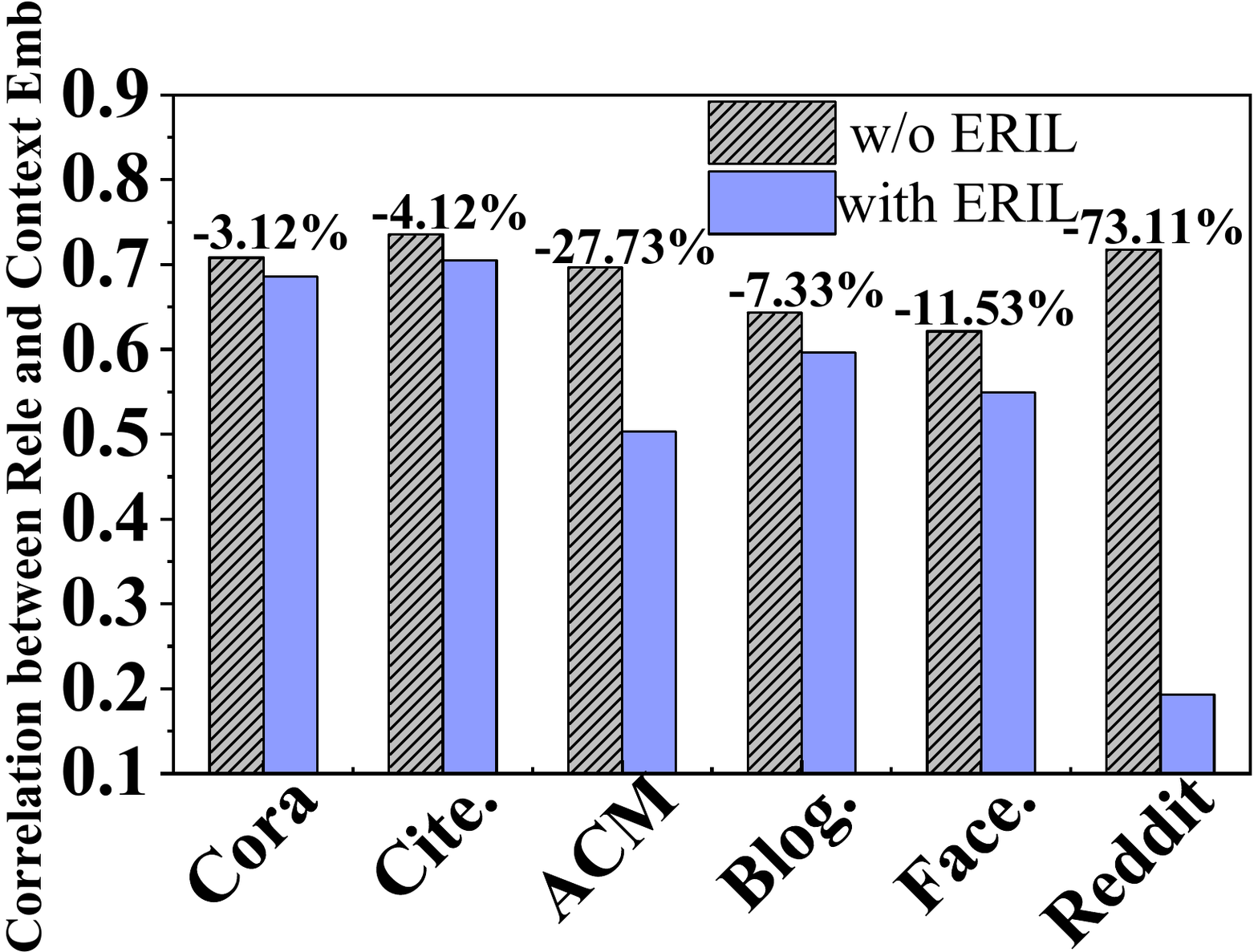}
        \label{fig:efficiency_yelpchi}
    \end{subfigure}
    \hfill
    \begin{subfigure}[b]{0.48\columnwidth}
        \centering
        \includegraphics[width=\textwidth]{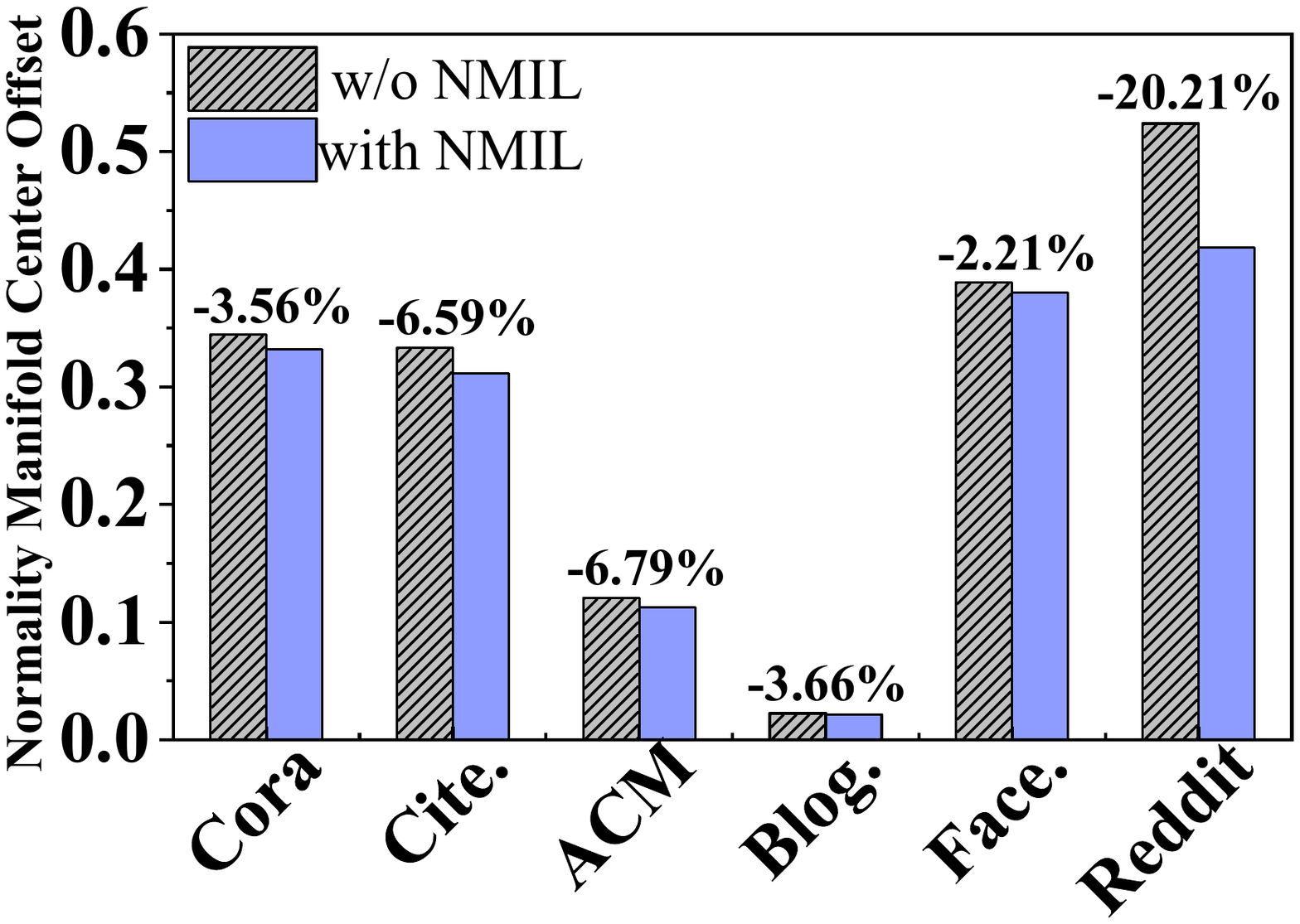}
        \label{fig:lambda_amazon}
    \end{subfigure}

    \caption{Effectiveness of ERIL and NMIL in mitigating prior biases.}    \label{fig:analysis_compact}
\end{figure}

\noindent\textbf{How ERIL and NMIL Mitigate Domain Shifts.} To further investigate how each core component mitigates domain shift from a role-and-normality perspective, we conduct further analysis on Figure~\ref{fig:analysis_compact}. As shown on the left, utilizing ERIL can significantly reduce the correlation between role and context embedding among all of the datasets. Notably, it demonstrates outstanding entity role shift reduction capabilities on  Reddit (-73.11\%) and ACM (-27.73\%), confirming its effectiveness in removing role bias. Moreover, as shown on the right, using NMIL during training reduces the normality manifold center offset among all datasets, without any further test-time adaptation. This confirms the existence of normality reference bias established during backbone pretraining, and further proves the effectiveness of NMIL on removing such prior. Moreover, the varying reductions across datasets further reflect the heterogeneity of their normality manifolds, motivating few-shot domain shift calibration. Overall, these results validate both modules and demonstrate that the role-and-normality axes provide an effective lens for analyzing entity-level domain shifts in Generalist GAD.

\begin{table}[t]
\centering
\resizebox{0.47\textwidth}{!}{%
\begin{tabular}{l|cccc}
\toprule
\textbf{Method} 
& \textbf{Cora} 
& \textbf{ACM} 
& \textbf{BlogCatalog} 
& \textbf{Facebook} \\ 
\midrule
ARC
& 87.45 $\pm$ 0.74
& 79.88 $\pm$ 0.28
& 74.76 $\pm$ 0.06
& 67.56 $\pm$ 1.60 \\

+ERIL
& 87.52 $\pm$ 0.46
& 94.84 $\pm$ 1.75
& 75.28 $\pm$ 0.77
& 69.20 $\pm$ 2.28 \\

+NMIL
& 87.65 $\pm$ 0.34
& 80.76 $\pm$ 0.18
& 74.99 $\pm$ 0.16
& 68.53 $\pm$ 1.45 \\

+ERIL+NMIL
& \best{87.86 $\pm$ 0.32}
& \best{95.01 $\pm$ 0.98}
& \best{75.49 $\pm$ 0.66}
& \best{69.71 $\pm$ 1.87} \\ 
\midrule

IA-GGAD
& 88.68 $\pm$ 0.53
& 93.49 $\pm$ 0.57
& 75.28 $\pm$ 0.21
& 80.03 $\pm$ 1.09 \\

+ERIL
& 89.17 $\pm$ 0.53
& 94.61 $\pm$ 0.34
& 75.43 $\pm$ 1.38
& 80.88 $\pm$ 1.61 \\

+NMIL
& 88.91 $\pm$ 0.30
& 93.74 $\pm$ 0.20
& 75.34 $\pm$ 0.16
& 80.58 $\pm$ 1.19 \\

+ERIL+NMIL
& \best{89.29 $\pm$ 0.43}
& \best{95.12 $\pm$ 0.28}
& \best{75.52 $\pm$ 1.12}
& \best{81.41 $\pm$ 1.83} \\ 
\bottomrule
\end{tabular}%
}
\caption{Performance evaluation of \ourmethod integrated across various generalist GAD backbones.}
\label{tab:backbone_small}
\end{table}

\noindent\textbf{Generalizability to Different Generalist GAD Methods.} To evaluate the backbone-agnostic applicability of \ourmethod, we integrate it with different Generalist GAD backbones and compare their performance before and after integration. The experimental results are shown in  Table~\ref{tab:backbone_small}, and the complete results are included in Appendix~\ref{app:E.3}. The experimental results indicate that, despite substantial architectural differences among the backbones, \ourmethod consistently improves their performance across diverse datasets. This demonstrates the versatility of our backbone-agnostic framework, rather than being tailored to a specific architecture. By readily incorporating ERIL and NMIL into different backbones, it can correct biased knowledge and reduce entity role shift and normality manifold shift, respectively.

\section{Conclusion}
In this work, we propose \ourmethod, a backbone-agnostic framework for generalist GAD based on our new entity-level formulation of cross-domain shift along entity role shift and normality manifold shift. To enhance generalizability, \ourmethod mitigates the two source domain biases via entity role-invariant and normality manifold-Invariant learning, respectively. Moreover, \ourmethod enables few-shot domain shift calibration to utilize target domain supervision when available.  Extensive experiments on eight real-world datasets demonstrate that \ourmethod consistently outperforms competing methods and improves the cross-domain generalizability of existing generalist GAD backbones. 
In future work, we aim to extend \ourmethod beyond its current few-shot setting by incorporating continual learning and anomaly supervision when available, enabling progressive refinement and adaptation to evolving target domains. We also plan to extend \ourmethod to dynamic and heterogeneous graphs, where temporal interactions and diverse entity types introduce more complex forms of role and normality shifts.

\section{Acknowledgments}
The work of Enguang Zuo was supported by the Key Research and Development Program of the Xinjiang Uygur Autonomous Region (2025B03043) and the Xinjiang Uygur Autonomous Region "Tianchi Talents" Introduction Program.

\bibliography{aaai2027}

@article{pourhabibi2020fraud,
  title={Fraud detection: A systematic literature review of graph-based anomaly detection approaches},
  author={Pourhabibi, Tahereh and Ong, Kok-Leong and Kam, Booi H and Boo, Yee Ling},
  journal={Decision Support Systems},
  volume={133},
  pages={113303},
  year={2020},
  publisher={Elsevier}
}

@article{li2022internet,
  title={Internet financial fraud detection based on graph learning},
  author={Li, Ranran and Liu, Zhaowei and Ma, Yuanqing and Yang, Dong and Sun, Shuaijie},
  journal={IEEE Transactions on Computational Social Systems},
  volume={10},
  number={3},
  pages={1394--1401},
  year={2022},
  publisher={IEEE}
}

@inproceedings{kipf2017iclr-semi,
  title     = {{Semi-Supervised Classification with Graph Convolutional Networks}},
  author    = {Kipf, Thomas N. and Welling, Max},
  booktitle = {International Conference on Learning Representations},
  year      = {2017},
  url       = {https://mlanthology.org/iclr/2017/kipf2017iclr-semi/}
}

@inproceedings{ding2019deep,
  title={Deep anomaly detection on attributed networks},
  author={Ding, Kaize and Li, Jundong and Bhanushali, Rohit and Liu, Huan},
  booktitle={Proceedings of the 2019 SIAM international conference on data mining},
  pages={594--602},
  year={2019},
  organization={SIAM}
}

@ARTICLE{9395172,
  author={Liu, Yixin and Li, Zhao and Pan, Shirui and Gong, Chen and Zhou, Chuan and Karypis, George},
  journal={IEEE Transactions on Neural Networks and Learning Systems}, 
  title={Anomaly Detection on Attributed Networks via Contrastive Self-Supervised Learning}, 
  year={2022},
  volume={33},
  number={6},
  pages={2378-2392},
  doi={10.1109/TNNLS.2021.3068344}}

@article{c12,
  title={Arc: A generalist graph anomaly detector with in-context learning},
  author={Liu, Yixin and Li, Shiyuan and Zheng, Yu and Chen, Qingfeng and Zhang, Chengqi and Pan, Shirui},
  journal={Advances in Neural Information Processing Systems},
  volume={37},
  pages={50772--50804},
  year={2024}
}

@inproceedings{c13,
  title={Rethinking graph neural networks for anomaly detection},
  author={Tang, Jianheng and Li, Jiajin and Gao, Ziqi and Li, Jia},
  booktitle={International conference on machine learning},
  pages={21076--21089},
  year={2022},
  organization={PMLR}
}

@inproceedings{c14,
  title={Comga: Community-aware attributed graph anomaly detection},
  author={Luo, Xuexiong and Wu, Jia and Beheshti, Amin and Yang, Jian and Zhang, Xiankun and Wang, Yuan and Xue, Shan},
  booktitle={Proceedings of the fifteenth ACM international conference on web search and data mining},
  pages={657--665},
  year={2022}
}

@inproceedings{c15,
  title={Alleviating structural distribution shift in graph anomaly detection},
  author={Gao, Yuan and Wang, Xiang and He, Xiangnan and Liu, Zhenguang and Feng, Huamin and Zhang, Yongdong},
  booktitle={Proceedings of the sixteenth ACM international conference on web search and data mining},
  pages={357--365},
  year={2023}
}

@inproceedings{c16,
    title={Boost then Convolve: Gradient Boosting Meets Graph Neural Networks},
    author={Sergei Ivanov and Liudmila Prokhorenkova},
    booktitle={International Conference on Learning Representations},
    year={2021},
    url={https://openreview.net/forum?id=ebS5NUfoMKL}
}

@inproceedings{c17,
  title={Addressing heterophily in graph anomaly detection: A perspective of graph spectrum},
  author={Gao, Yuan and Wang, Xiang and He, Xiangnan and Liu, Zhenguang and Feng, Huamin and Zhang, Yongdong},
  booktitle={Proceedings of the ACM web conference 2023},
  pages={1528--1538},
  year={2023}
}

@article{c18,
  title={Counterfactual data augmentation with denoising diffusion for graph anomaly detection},
  author={Xiao, Chunjing and Pang, Shikang and Xu, Xovee and Li, Xuan and Trajcevski, Goce and Zhou, Fan},
  journal={IEEE Transactions on Computational Social Systems},
  volume={11},
  number={6},
  pages={7555--7567},
  year={2024},
  publisher={IEEE}
}

@article{c19,
  title={Generative semi-supervised graph anomaly detection},
  author={Qiao, Hezhe and Wen, Qingsong and Li, Xiaoli and Lim, Ee-Peng and Pang, Guansong},
  journal={Advances in neural information processing systems},
  volume={37},
  pages={4660--4688},
  year={2024}
}

@inproceedings{c20,
  title     = {{Hop-Count Based Self-Supervised Anomaly Detection on Attributed Networks}},
  author    = {Huang, Tianjin and Pei, Yulong and Menkovski, Vlado and Pechenizkiy, Mykola},
  booktitle = {European Conference on Machine Learning and Principles and Practice of Knowledge Discovery in Databases},
  year      = {2022},
  pages     = {225-241},
  doi       = {10.1007/978-3-031-26387-3_14},
  url       = {https://mlanthology.org/ecmlpkdd/2022/huang2022ecmlpkdd-hopcount/}
}

@article{c21,
  title={Truncated affinity maximization: One-class homophily modeling for graph anomaly detection},
  author={Qiao, Hezhe and Pang, Guansong},
  journal={Advances in Neural Information Processing Systems},
  volume={36},
  pages={49490--49512},
  year={2023}
}

@inproceedings{c22,
  title     = {GCTAM: Global and Contextual Truncated Affinity Combined Maximization Model For Unsupervised Graph Anomaly Detection},
  author    = {Zhang, Xiong and Peng, Hong and He, Zhenli and Xie, Cheng and Jin, Xin and Jiang, Hua},
  booktitle = {Proceedings of the Thirty-Fourth International Joint Conference on
               Artificial Intelligence, {IJCAI-25}},
  publisher = {International Joint Conferences on Artificial Intelligence Organization},
  editor    = {James Kwok},
  pages     = {3642--3650},
  year      = {2025},
  month     = {8},
  note      = {Main Track},
  doi       = {10.24963/ijcai.2025/405},
  url       = {https://doi.org/10.24963/ijcai.2025/405},
}

@inproceedings{c23,
  title     = {Zero-shot Generalist Graph Anomaly Detection with Unified Neighborhood Prompts},
  author    = {Niu, Chaoxi and Qiao, Hezhe and Chen, Changlu and Chen, Ling and Pang, Guansong},
  booktitle = {Proceedings of the Thirty-Fourth International Joint Conference on
               Artificial Intelligence, {IJCAI-25}},
  publisher = {International Joint Conferences on Artificial Intelligence Organization},
  editor    = {James Kwok},
  pages     = {3226--3234},
  year      = {2025},
  month     = {8},
  note      = {Main Track},
  doi       = {10.24963/ijcai.2025/359},
  url       = {https://doi.org/10.24963/ijcai.2025/359},
}

@article{c24,
  title={AnomalyGFM: Graph Foundation Model for Zero/Few-shot Anomaly Detection},
  author={Hezhe Qiao and Chaoxi Niu and Ling Chen and Guansong Pang},
  journal={Proceedings of the 31st ACM SIGKDD Conference on Knowledge Discovery and Data Mining V.2},
  year={2025},
  url={https://api.semanticscholar.org/CorpusID:276317535}
}

@article{c25,
  title={Ia-ggad: Zero-shot generalist graph anomaly detection via invariant and affinity learning},
  author={Zhang, Xiong and He, Zhenli and Fu, Changlong and Xie, Cheng},
  journal={Advances in Neural Information Processing Systems},
  volume={38},
  pages={83728--83760},
  year={2026}
}

@article{c26,
  title={Gadbench: Revisiting and benchmarking supervised graph anomaly detection},
  author={Tang, Jianheng and Hua, Fengrui and Gao, Ziqi and Zhao, Peilin and Li, Jia},
  journal={Advances in Neural Information Processing Systems},
  volume={36},
  pages={29628--29653},
  year={2023}
}

@inproceedings{c27,
  title={Graph attention networks},
  author={Veli{\v{c}}kovi{\'c}, Petar and Cucurull, Guillem and Casanova, Arantxa and Romero, Adriana and Lio, Pietro and Bengio, Yoshua and others},
  booktitle={International conference on learning representations},
  volume={6},
  number={2},
  year={2018},
  organization={Ithaca}
}

@inproceedings{c28,
  title={Smoothgnn: Smoothing-aware gnn for unsupervised node anomaly detection},
  author={Dong, Xiangyu and Zhang, Xingyi and Sun, Yanni and Chen, Lei and Yuan, Mingxuan and Wang, Sibo},
  booktitle={Proceedings of the ACM on Web Conference 2025},
  pages={1225--1236},
  year={2025}
}

@article{c30,
  title={Collective classification in network data},
  author={Sen, Prithviraj and Namata, Galileo and Bilgic, Mustafa and Getoor, Lise and Gallagher, Brian and Eliassi-Rad, Tina},
  journal={AI magazine},
  volume={29},
  number={3},
  pages={93--106},
  year={2008},
  publisher={Wiley Online Library}
}

@inproceedings{c31,
  title={Arnetminer: extraction and mining of academic social networks},
  author={Tang, Jie and Zhang, Jing and Yao, Limin and Li, Juanzi and Zhang, Li and Su, Zhong},
  booktitle={Proceedings of the 14th ACM SIGKDD international conference on Knowledge discovery and data mining},
  pages={990--998},
  year={2008}
}

@inproceedings{c32,
  title={Contrastive attributed network anomaly detection with data augmentation},
  author={Xu, Zhiming and Huang, Xiao and Zhao, Yue and Dong, Yushun and Li, Jundong},
  booktitle={Pacific-Asia conference on knowledge discovery and data mining},
  pages={444--457},
  year={2022},
  organization={Springer}
}

@inproceedings{c33,
  title={Predicting dynamic embedding trajectory in temporal interaction networks},
  author={Kumar, Srijan and Zhang, Xikun and Leskovec, Jure},
  booktitle={Proceedings of the 25th ACM SIGKDD international conference on knowledge discovery \& data mining},
  pages={1269--1278},
  year={2019}
}

@inproceedings{c34,
    title={A critical look at the evaluation of {GNN}s under heterophily: Are we really making progress?},
    author={Oleg Platonov and Denis Kuznedelev and Michael Diskin and Artem Babenko and Liudmila Prokhorenkova},
    booktitle={The Eleventh International Conference on Learning Representations },
    year={2023},
    url={https://openreview.net/forum?id=tJbbQfw-5wv}
}

@inproceedings{c35,
  title={Collective opinion spam detection: Bridging review networks and metadata},
  author={Rayana, Shebuti and Akoglu, Leman},
  booktitle={Proceedings of the 21th acm sigkdd international conference on knowledge discovery and data mining},
  pages={985--994},
  year={2015}
}

@inproceedings{c36,
  title={From amateurs to connoisseurs: modeling the evolution of user expertise through online reviews},
  author={McAuley, Julian John and Leskovec, Jure},
  booktitle={Proceedings of the 22nd international conference on World Wide Web},
  pages={897--908},
  year={2013}
}

@inproceedings{c37,
  title={What yelp fake review filter might be doing?},
  author={Mukherjee, Arjun and Venkataraman, Vivek and Liu, Bing and Glance, Natalie},
  booktitle={Proceedings of the international AAAI conference on web and social media},
  volume={7},
  number={1},
  pages={409--418},
  year={2013}
}

@inproceedings{pan2025survey,
  author={J. Pan and Y. Zheng and Y. Tan and Y. Liu},
  title={A Survey of Generalization of Graph Anomaly Detection: From Transfer Learning to Foundation Models},
  booktitle={2025 IEEE International Conference on Knowledge Graph (ICKG)},
  pages={316-323},
  year={2025},
  doi={10.1109/ICKG66886.2025.00048},
  publisher={IEEE}
}

@article{liu2025graph,
  title={Graph foundation models: Concepts, opportunities and challenges},
  author={Liu, Jiawei and Yang, Cheng and Lu, Zhiyuan and Chen, Junze and Li, Yibo and Zhang, Mengmei and Bai, Ting and Fang, Yuan and Sun, Lichao and Yu, Philip S and others},
  journal={IEEE Transactions on Pattern Analysis and Machine Intelligence},
  year={2025},
  publisher={IEEE}
}

@inproceedings{pan2026correcting,
  title={Correcting false alarms from unseen: Adapting graph anomaly detectors at test time},
  author={Pan, Junjun and Liu, Yixin and Zhou, Chuan and Xiong, Fei and Liew, Alan Wee-Chung and Pan, Shirui},
  booktitle={Proceedings of the AAAI Conference on Artificial Intelligence},
  volume={40},
  number={29},
  pages={24691--24699},
  year={2026}
}

@inproceedings{zhang2021graphless,
      title={Graph-less Neural Networks: Teaching Old MLPs New Tricks via Distillation}, 
      author={Shichang Zhang and Yozen Liu and Yizhou Sun and Neil Shah},
      booktitle={International Conference on Learning Representations},
      year={2022},
      url={https://arxiv.org/abs/2110.08727}
}

@inproceedings{gao2023alleviating,
  title={Alleviating structural distribution shift in graph anomaly detection},
  author={Gao, Yuan and Wang, Xiang and He, Xiangnan and Liu, Zhenguang and Feng, Huamin and Zhang, Yongdong},
  booktitle={Proceedings of the sixteenth ACM international conference on web search and data mining},
  pages={357--365},
  year={2023}
}

@inproceedings{zhuo2025effective,
  title={Effective instruction parsing plugin for complex logical query answering on knowledge graphs},
  author={Zhuo, Xingrui and Wang, Jiapu and Wu, Gongqing and Pan, Shirui and Wu, Xindong},
  booktitle={Proceedings of the ACM on Web Conference 2025},
  pages={4780--4792},
  year={2025}
}

@article{zhao2026hybrid,
  title={Hybrid-collaborative augmentation and contrastive sample adaptive-differential awareness for robust attributed graph clustering},
  author={Zhao, Tianxiang and Wang, Youqing and Wang, Jinlu and Wang, Jiapu and Cui, Mingliang and Gao, Junbin and Guo, Jipeng},
  journal={Advances in Neural Information Processing Systems},
  volume={38},
  pages={115969--115994},
  year={2026}
}

@inproceedings{ijcai2025p413,
  title     = {Progressive Prefix-Memory Tuning for Complex Logical Query Answering on Knowledge Graphs},
  author    = {Zhuo, Xingrui and Pan, Shirui and Wang, Jiapu and Wu, Gongqing and Zhang, Zan and Li, Rui and Wei, Zizhong and Wu, Xindong},
  booktitle = {Proceedings of the Thirty-Fourth International Joint Conference on
               Artificial Intelligence},
  pages     = {3716--3724},
  year={2025}
}

@article{wang2024large,
  title={Large language models-guided dynamic adaptation for temporal knowledge graph reasoning},
  author={Wang, Jiapu and Sun, Kai and Luo, Linhao and Wei, Wei and Hu, Yongli and Liew, Alan W and Pan, Shirui and Yin, Baocai},
  journal={Advances in Neural Information Processing Systems},
  volume={37},
  pages={8384--8410},
  year={2024}
}

@article{wang2023survey,
  title={A survey on temporal knowledge graph completion: Taxonomy, progress, and prospects},
  author={Wang, Jiapu and Wang, Boyue and Qiu, Meikang and Pan, Shirui and Xiong, Bo and Liu, Heng and Luo, Linhao and Liu, Tengfei and Hu, Yongli and Yin, Baocai and others},
  journal={arXiv preprint arXiv:2308.02457},
  year={2023}
}

@article{wang2026comgrl,
  title={ComGRL: Comprehensive graph representation learning from local to global bridged by mixup},
  author={Wang, Jinlu and Sun, Yanfeng and Wang, Jiapu and Gao, Junbin and Wang, Shaofan and Yin, Baocai and Guo, Jipeng},
  journal={IEEE Transactions on Computational Social Systems},
  year={2026}
}

@article{wang2026temporal,
  title={Temporal Evidence-Parameter Co-Alignment for LLM Reasoning over Temporal Knowledge Graphs},
  author={Wang, Jiapu},
  journal={arXiv preprint arXiv:2610.28176},
  year={2026}
}

@inproceedings{pan2023prem,
  title={Prem: A simple yet effective approach for node-level graph anomaly detection},
  author={Pan, Junjun and Liu, Yixin and Zheng, Yizhen and Pan, Shirui},
  booktitle={2023 IEEE International Conference on Data Mining (ICDM)},
  pages={1253--1258},
  year={2023},
  organization={IEEE}
}

@inproceedings{pan2026explainable,
  title={Explainable and fine-grained safeguarding of llm multi-agent systems via bi-level graph anomaly detection},
  author={Pan, Junjun and Liu, Yixin and Miao, Rui and Ding, Kaize and Zheng, Yu and Nguyen, Quoc Viet Hung and Liew, Alan Wee-Chung and Pan, Shirui},
  booktitle={Proceedings of the 64th Annual Meeting of the Association for Computational Linguistics (Volume 1: Long Papers)},
  pages={30491--30506},
  year={2026}
}

@ARTICLE{9556511,
  author={Ding, Kaize and Shu, Kai and Shan, Xuan and Li, Jundong and Liu, Huan},
  journal={IEEE Transactions on Neural Networks and Learning Systems}, 
  title={Cross-Domain Graph Anomaly Detection}, 
  year={2022},
  volume={33},
  number={6},
  pages={2406-2415},
  doi={10.1109/TNNLS.2021.3110982}}

@inproceedings{
wang2025openset,
title={Open-Set Graph Anomaly Detection via Normal Structure Regularisation},
author={Qizhou Wang and Guansong Pang and Mahsa Salehi and Xiaokun Xia and Christopher Leckie},
booktitle={The Thirteenth International Conference on Learning Representations},
year={2025},
url={https://openreview.net/forum?id=kSvoX0xdlO}
}

\clearpage
\section{ Appendix}
\appendix  
\setcounter{secnumdepth}{2}
\setcounter{section}{0}
\renewcommand{\thesection}{\Alph{section}}
\renewcommand{\thesubsection}{\Alph{section}.\arabic{subsection}}
\renewcommand{\thesubsubsection}{\Alph{section}.\arabic{subsection}.\arabic{subsubsection}}

\section{Additional Analysis of Source-specific Contextual Bias}
\label{app:A}
As source-specific contextual priors are not shared between domains, this results in bias and contributes to domain shift. In this section, we further discuss it in detail by providing in-depth analysis on entity-role shift and normality-manifold shift, including its source and how it impacts the anomaly detection. 

\subsection{Entity Role Shift Induces Role-Prior Bias}
\label{app:A.1}
In Generalist GAD, an entity's role—jointly defined by its attributes and structural context—provides the contextual prior for interpreting its expected behavior. The anomaly scoring function effectively estimates the posterior probability that an entity is anomalous given its role.

During source-domain pretraining, the model learns the conditional posterior:
\begin{equation}P_{\mathcal{G}_s}(Y\mid R)=\frac{P_{\mathcal{G}_s}(R\mid Y)\cdot P_{\mathcal{G}_s}(Y)}{P_{\mathcal{G}_s}(R)}.\end{equation}

Due to cross-domain heterogeneity, the prior distribution of entity roles conditioned on the semantic label shifts across domains:
\begin{equation}P_{\mathcal{G}_s}(R\mid Y=y)\neq P_{\mathcal{G}_t}(R\mid Y=y),\quad y\in\{0,1\}.
\end{equation}

\noindent\textbf{Role-Prior Bias.} Under Entity Role Shift, the anomaly scoring posterior learned from the source domain does not generalize to the target domain:
\begin{equation}P_{\mathcal{G}_s}(Y\mid R)\neq P_{\mathcal{G}_t}(Y\mid R).\end{equation}

\noindent\textbf{Proof.} For any domain $\mathcal{G}$, the marginal role distribution is:
\begin{equation}P_{\mathcal{G}}(R)=\sum_{y\in\{0,1\}}P_{\mathcal{G}}(R\mid Y=y)\cdot P_{\mathcal{G}}(Y=y).\end{equation}
Since $P_{\mathcal{G}_s}(R\mid Y=y)\neq P_{\mathcal{G}_t}(R\mid Y=y)$ for at least one $y$, and class priors may also differ, we have $P_{\mathcal{G}_s}(R)\neq P_{\mathcal{G}_t}(R)$ for some $R$.By Bayes' theorem:
\begin{equation}P_{\mathcal{G}_s}(Y=y\mid R)=\frac{P_{\mathcal{G}_s}(R\mid Y=y)\cdot P_{\mathcal{G}_s}(Y=y)}{P_{\mathcal{G}_s}(R)},\end{equation}
\begin{equation}P_{\mathcal{G}_t}(Y=y\mid R)=\frac{P_{\mathcal{G}_t}(R\mid Y=y)\cdot P_{\mathcal{G}_t}(Y=y)}{P_{\mathcal{G}_t}(R)},\end{equation}

Since numerators and denominators both change independently, the posteriors differ in general, i.e., $P_{\mathcal{G}_s}(Y \mid R) \neq P_{\mathcal{G}_t}(Y \mid R)$.

This analysis rigorously establishes that source-pretrained anomaly knowledge is entangled with source-specific role priors. When entity roles shift in the target domain, the contextual priors underlying anomaly detection no longer hold, inducing a role-prior bias. This directly motivates our Entity Role-Invariant Learning, which explicitly decouples the encoder from source-specific role priors by calibrating role-conditioned contexts.

Role-prior shift also induces feature-marginal drift. Marginalizing over roles:
\begin{equation}P_\mathcal{G}(\mathbf{z}\mid Y=y)=\int_\mathcal{R}P(\mathbf{z}\mid R,Y=y)\cdot P_\mathcal{G}(R\mid Y=y)d\mathcal{R}.\end{equation}
Even if $P(\mathbf{z}\mid R,Y)$ is domain-invariant, the shift in $P_{\mathcal{G}}(R\mid Y=y)$ yields:
\begin{equation}P_{\mathcal{G}_s}(\mathbf{z}\mid Y=y)\neq P_{\mathcal{G}_t}(\mathbf{z}\mid Y=y),\end{equation}
further corroborating the need for role-invariant learning.

\subsection{Normality Manifold Shift Induces Normality-Reference Bias}
\label{app:A.2}
Beyond entity roles, the normality manifold—the geometric structure formed by normal entities in the representation space—provides the reference against which anomalous deviations are measured. Let's utilize $\mathbf{p}_{\mathrm{prior}}=\sum_{k=1}^Mw_k\mathbf{p}_k$ to denote the source-domain normality center obtained by weighted aggregation of the $M$ source prototypes $\{\mathbf{p}_k\}_{k=1}^M$, where $w_k$ are normalized matching weights computed from few-shot target support nodes. We can further utilize $\mathbf{p}_{\mathrm{target}}=\frac{1}{|\mathcal{S}|}\sum_{v\in\mathcal{S}}\mathbf{z}_v$ to denote the empirical target-domain normality center estimated from the few labeled normal support nodes $S$. Hence, the Normality Manifold Shift can be formally characterized by:
\begin{equation}\Delta\mathbf{p}=\mathbf{p}_\mathrm{target}-\mathbf{p}_\mathrm{prior},\end{equation}
which estimates how the source-domain normality reference is systematically offset from the target-domain normality reference.

\noindent\textbf{Normality-Reference Bias.} Under Normality Manifold Shift, using source-domain normality prototypes as the reference for target-domain anomaly scoring introduces a systematic bias.

\noindent\textbf{Proof.} For a target-domain node $v$ with representation $\mathbf{z}_v$, the anomaly score against the source normality center is:
\begin{equation}s_v^{\mathrm{source}}=\|\mathbf{z}_v-\mathbf{p}_{\mathrm{prior}}\|_2.\end{equation}

The ideal score against the target normality center would be:
\begin{equation}s_v^\mathrm{true}=\|\mathbf{z}_v-\mathbf{p}_\mathrm{target}\|_2.\end{equation}

The absolute bias introduced by using the source reference is bounded by the triangle inequality:
\begin{equation}
\begin{split}
\left| s_v^{\mathrm{surce}} - s_v^{\mathrm{true}} \right|
&= \left| \left\| \mathbf{z}_v - \mathbf{p}_{\mathrm{prior}} \right\|_2
      - \left\| \mathbf{z}_v - \mathbf{p}_{\mathrm{target}} \right\|_2 \right| \\
&\leq \left\| \mathbf{p}_{\mathrm{target}} - \mathbf{p}_{\mathrm{prior}} \right\|_2 = \left\| \Delta \mathbf{p} \right\|_2.
\end{split}
\end{equation}

When $\Delta p\neq0$, this bias is strictly positive for a non-negligible subset of nodes.

Therefore, Normality Manifold Shift induces a normality-reference bias: the source-pretrained normality prototypes are anchored to source-domain semantics and fail to provide a valid reference for target-domain anomaly discrimination. This analysis provides the theoretical foundation for our Normality Manifold-Invariant Learning, which encourages the encoder to capture deviation patterns transferable across different normality manifolds.

\section{Algorithms and Complexity Analysis}
\subsection{Algorithms}

\label{app:C.1}

In Algorithm~\ref{alg:algorithm}, we present the  workflow of~\ourmethod. Its overall framework follows a two-stage execution process. In the first stage, \ourmethod performs source-domain debiasing by jointly optimizing Entity Role-Invariant Learning and Normality Manifold-Invariant Learning, thereby mitigating source-specific role-prior bias and normality-reference bias for more generalizable anomaly knowledge learning. In the second stage, the learned model parameters are frozen, and Few-Shot Domain Shift Calibration is conducted using a small set of normal support nodes from the target domain to adapt the source normality prototypes. This process clearly separates source-domain debiasing from target-domain lightweight calibration, enabling cross-domain generalization without target-domain fine-tuning.
\subsection{Complexity Analysis}
\label{app:C.2}

To comprehensively evaluate the scalability of the~\ourmethod model in large-scale networks, we conducted a detailed breakdown of its time complexity during the training and inference phases. Let $N$ denote the number of nodes, $E$ the number of edges, $d$ the aligned feature dimensiona, $h$ the dimension of the hidden layer, $K$ the order of multi-hop feature propagation, and $M$ the number of normal prototypes.

During the training phase, the computational overhead of~\ourmethod primarily originates from two core modules: ERIL and NMIL. ERIL first constructs the multi-scale context embedding $c_v$ with a complexity of $O(K|E|d)$; subsequently, it extracts the role-statistic vector $\phi_v$, generates the role descriptor $r_v$, removes role bias to obtain $z_v$, and evaluates the loss $\mathcal{L}_{\text{role}}$ with a complexity of $O(|E|d + Nd)$; NMIL performs $I$ iterations of K-Means clustering over normal training nodes to extract $M$ prototypes, and evaluates the loss $\mathcal{L}_{\text{proto}}$ with a complexity of $O(INMd + NMd)$. The overall time complexity per iteration during the training phase is $\mathcal{O}(K|E|d + Nd + INMd + NMd)$.

During the inference phase, the pretrained model parameters remain frozen, with only few-shot domain shift calibration being executed: the model first calculates the target normality center $p_{\text{target}}$ using a small set of normal support nodes $S$ from the target domain (satisfying $|S| \ll N$), and derives the source center $p_{\text{prior}}$ and the offset $\Delta p$ via similarity-weighted aggregation against the $M$ source normality prototypes $p_k \in \mathcal{P}$, with an overhead of $O(|S|d + Md)$; subsequently, it computes the calibrated unbiased anomaly score $s_v^{\text{unbiased}}$ for target graph nodes and fuses it with the original score, with an overhead of $O(NMd)$.

\begin{algorithm}[t]
\caption{\ourmethod Training and Inference Framework}
\label{alg:algorithm}
\small
\textbf{Input}: Source graphs $\mathcal{G}_s$, Unseen target graph $\mathcal{G}_t$, Normal support set $S \subset \mathcal{V}_t$ for $\mathcal{G}_t$, Multi-hop propagation scale $K$, Number of prototypes $M$.\\
\textbf{Output}: Anomaly scores $\mathcal{S}(v)$ for all nodes $v \in \mathcal{G}_t$.
\begin{algorithmic}[1]

\Statex \textit{Phase 1: Source-Domain Debiasing via ERIL and NMIL}
\State Initialize backbone encoder $\text{Encoder}_\theta$ and feature aligner.
\While{not converged}
    \For{each source graph $\mathcal{G} \in \mathcal{G}_s$}
        \State Perform feature alignment $\hat{X} = \text{Aligner}(X, \mathcal{G})$ and extract base embeddings $h_v^{(0)} = \text{Encoder}_\theta(\hat{X}, A)$.
        \State Propagate node embeddings over $K$ hops: $h_v^{(k)} = [D^{-\frac{1}{2}} A D^{-\frac{1}{2}} h^{(k-1)}]_v, \, \forall k \in \{1, \dots, K\}$.
        \State Construct multi-scale context embedding $c_v = h_v^{(1)} \oplus \dots \oplus h_v^{(K)}$.
        \State Extract role statistics $\phi_v$; Obtain normalized role descriptor $r_v = \text{MLP}(\text{Z-score}(\phi_v))$.
        \State Remove role bias: $z_v = c_v - r_v$.
        \State Compute Entity Role-Invariant loss \(\mathcal{L}_\text{role}\) via correlation minimization:
        \Statex \qquad \(\mathcal{L}_{\mathrm{role}} = \frac{1}{d_z d_r} \left\| \operatorname{Corr}_{\mathcal{N}^+}(\mathbf{Z}, \mathbf{R}) \right\|_F^2\).
        \State Execute K-Means clustering on $z_v$ for normal nodes $v \in \mathcal{N}^+$ to update $M$ prototypes $\mathcal{P} = \{p_1, \dots, p_M\}$.
        \State Compute Normality Manifold-Invariant loss $\mathcal{L}_\text{proto}$.
        \State Update parameters $\theta$ by minimizing $\mathcal{L}_\text{total} = \mathcal{L}_\text{role} + \lambda \mathcal{L}_\text{proto}$.
    \EndFor
\EndWhile

\Statex \textit{Phase 2: Target-Domain Adaptation via Few-Shot Calibration \& Score Fusion}
\State Freeze model parameters $\theta$.
\State Forward target graph $\mathcal{G}_t$ to extract backbone anomaly scores $s_v$ and role-bias-reduced embeddings $z_v$.
\State Compute empirical target normality center: $p_\text{target} = \frac{1}{|S|} \sum_{v \in S} z_v$.
\State Compute matching weights $w_k$ based on similarity to $p_{target}$ and aggregate prior center: $p_\text{prior} = \sum_{k=1}^M w_k p_k$.
\State Estimate manifold center offset: $\Delta p = p_\text{target} - p_\text{prior}$.
\State Calibrate prototypes for the target domain: $\tilde{p}_k = p_k + \beta \Delta p, \, \forall k \in \{1, \dots, M\}$.
\State Compute bias-free anomaly score: $\tilde{s}_v$.
\State \textbf{return} $\mathcal{S}(v) = \alpha \cdot \text{Norm}(s_v) + (1 - \alpha) \cdot \text{Norm}(\tilde{s}_v)$.
\end{algorithmic}
\end{algorithm}

\section{Detailed Experimental Setup}
\label{app:D}

\subsection{Datasets Details}

\begin{table*}[t]
\centering
\begin{tabular}{l|c c| c c c c c c}
\toprule
Dataset & Train & Test & \#Nodes & \#Edges & \#Features & Avg. Degree & \#Anomaly & \%Anomaly \\ 
\midrule
\multicolumn{9}{c}{\textit{Citation network with injected anomalies}} \\ 
\midrule
Cora        & — & \checkmark & 2,708  & 5,429   & 1,433  & 3.90  & 150   & 5.53 \\
CiteSeer    & — & \checkmark & 3,327  & 4,732   & 3,703  & 2.77  & 150   & 4.50 \\
ACM         & — & \checkmark & 16,484 & 71,980  & 8,337  & 8.73  & 597   & 3.62 \\
PubMed      & \checkmark & — & 19,717 & 44,338  & 500    & 4.50  & 600   & 3.04 \\ 
\midrule
\multicolumn{9}{c}{\textit{Social network with injected anomalies}} \\ 
\midrule
BlogCatalog & — & \checkmark & 5,196  & 171,743 & 8,189  & 66.11 & 300   & 5.77 \\
Flickr      & \checkmark & — & 7,575  & 239,738 & 12,047 & 63.30 & 450   & 5.94 \\ 
\midrule
\multicolumn{9}{c}{\textit{Social network with real anomalies}} \\ 
\midrule
Facebook    & — & \checkmark & 1,081  & 55,104  & 576    & 50.97 & 25    & 2.31 \\
Weibo       & — & \checkmark & 8,405  & 407,963 & 400    & 48.53 & 868   & 10.30 \\
Reddit      & — & \checkmark & 10,984 & 168,016 & 64     & 15.30 & 366   & 3.33 \\
Questions   & \checkmark & — & 48,921 & 153,540 & 301    & 3.13  & 1,460 & 2.98 \\ 
\midrule
\multicolumn{9}{c}{\textit{Co-review network with real anomalies}} \\ 
\midrule
Amazon      & — & \checkmark & 10,244 & 175,608 & 25     & 17.18 & 693   & 6.76 \\
YelpChi     & \checkmark & — & 23,831 & 49,315  & 32     & 2.07  & 1,217 & 5.10 \\ 
\bottomrule
\end{tabular}
\caption{Data Set Statistics.}
\label{tab:datasets}
\end{table*}
\label{app:D.1}
To comprehensively evaluate the generalization ability of the proposed~\ourmethod model, we adopted the ARC~\citep{c12} evaluation benchmark and conducted experiments on 12 datasets covering four different network scenarios. Specifically, these scenarios include two types of synthetically generated anomalous graphs (i.e., citation networks and social networks with injected anomalies) and two types of real-world anomalous graphs (i.e., social networks and collaborative review networks with real anomalies). For each scenario, we used the network with the largest dataset as the training set and the remaining networks as the test set to fully evaluate the model’s generalization performance on unknown data, as shown in Table~\ref{tab:datasets}.

\begin{itemize}
   \item \textbf{Cora}, \textbf{CiteSeer}, \textbf{PubMed}\citep{c30} and \textbf{ACM}\citep{c31} are four citation networks. In a citation network, nodes represent scientific publications, and edges represent the citation relationships between them. Each publication is characterized by a bag-of-words representation of its node attribute vector, whose dimension is determined by the size of its respective vocabulary.

   \item \textbf{BlogCatalog} and \textbf{Flickr}\citep{ding2019deep} are social blog directories. Each user is represented as a node, and links between nodes symbolize mutual follow relationships. Node attributes include personalized text content generated by users within the social network, such as blog posts with tag descriptions or shared photos.

   \item \textbf{Facebook}\citep{c32} is a typical social network dataset. In this dataset, nodes represent users on the platform, and edges represent connections between users. As a social network graph containing real anomalies, it is often used to evaluate a model’s anomaly detection and generalization capabilities under real-world social topologies.

   \item \textbf{Weibo}\citep{c33} is a dataset containing data from users on the Weibo platform and their associated hashtags. Within a defined time window (e.g., 60 seconds), a user’s consecutive posts are flagged as potentially suspicious behavior. Users involved in at least one such instance are classified as “suspicious.” The original feature vector includes the location and bag-of-words features of Weibo posts.

   \item \textbf{Reddit}\citep{c33} is a forum-based social network dataset collected from the actual Reddit platform. In this dataset, each node in the graph represents a real user, and the edges reflect interactions between users. The text content of posts published by users is encoded into vector representations, which are used as node features. The dataset includes real anomaly labels; users who have been officially banned from the platform are marked as anomalous nodes.

   \item \textbf{Questions}\citep{c34} is a dataset derived from Yandex Q, a platform specifically designed for question-and-answer interactions. Nodes represent users, and the connections between nodes indicate whether a question-and-answer interaction occurred within a one-year timeframe. Node features are derived from the average of FastText embeddings of words in user descriptions, along with additional binary features to represent users without descriptions.

   \item \textbf{Amazon} and \textbf{YelpChi}\citep{c35, c36} are datasets concerning the relationships between users and reviews. Amazon aims to identify users who are paid to write fake reviews, and three distinct graph datasets were extracted from Amazon using different types of relationships to construct an adjacency matrix. YelpChi aims to identify anomalous reviews on Yelp.com that unfairly promote or disparage products or businesses. Based on different connections among users, product review texts, and time, three distinct graph datasets were obtained from Yelp~\citep{c35, c37}. In this work, we focus on Amazon-UPU (users who have reviewed at least one of the same product) and YelpChi-RUR (reviews posted by the same user).
\end{itemize}
\noindent\textbf{Exception Injection.} For datasets containing synthetically generated anomalies, we adopted the well-established strategies proposed by \citet{ding2019deep, 9395172} to construct structural and attribute anomalies, respectively. To ensure the objectivity of the evaluation, we directly used the standardized dataset released by ARC \citep{c12}, in which anomalies had already been pre-injected according to the aforementioned mechanisms.

\subsection{Baseline Description}
\label{app:D.2}
This paper ensures a fair and comprehensive evaluation of~\ourmethod by comparing it with seventeen mainstream baseline methods. Specifically, the baseline methods are categorized into the following three groups: six supervised paradigms, one semi-supervised paradigm, six unsupervised paradigms, and four Generalist GAD paradigms. These categories broadly reflect the current methodological framework in the field of graph anomaly detection, which includes several state-of-the-art (SOTA) models. This multidimensional baseline setup enables us to conduct in-depth comparisons and analyses of the model’s overall performance across different settings and scenarios.
\begin{itemize}
    \item \textbf{GCN:} As a pioneering model in the field of GNNs, it is known for its ability to process graph-structured data using neighborhood aggregation, which facilitates efficient node feature extraction and representation learning.

    \item \textbf{GAT:} By incorporating an attention mechanism into the GNN framework, we achieve dynamic weighting of node contributions. It optimizes its attention based on different downstream tasks to produce high-quality node representations.

    \item \textbf{DOMINANT:} This combines GCN and deep autoencoders, and its learning objective is to jointly reconstruct the adjacency matrix and node features. Its goal is to identify structural and attribute anomalies based on reconstruction errors.

    \item \textbf{BGNN:} This combines gradient-boosted decision trees (GBDT) with GNNs for graphs with tabular node features. It uses BDT to handle heterogeneous features, while the GNN accounts for the graph structure, significantly improving performance on various graphs with tabular features.

    \item \textbf{BWGNN:} This is a bandpass filter with both spectral and spatial localization, which can better handle the “right-shift” phenomenon in anomalies—that is, when spectral energy is concentrated at high frequencies rather than low frequencies.

    \item \textbf{GHRN:} This is a graph-based, heterogeneous-aware supervised GAD method. By emphasizing the high-frequency components of the graph, this method can effectively prune inter-class edges, thereby improving the overall performance of anomaly detection.

    \item \textbf{CoLA:} This is a contrastive self-supervised learning method for anomaly detection in graphs with node attributes. The framework captures the relationships between each node and its neighboring substructures in an unsupervised manner by sampling new contrastive instances and utilizing local graph information.

    \item \textbf{HCM-A:} This uses jump count prediction as a self-supervised task to better identify anomalies by modeling local and global contextual information. In addition, HCM-A designs two new anomaly scores and introduces Bayesian learning to train the model to detect anomalies.

    \item \textbf{TAM:} This is designed based on a class of homogeneity and local affinity. The learning objective of TAM is to perform end-to-end optimization of the proposed anomaly metric (i.e., affinity) on a truncated adjacency matrix.

    \item \textbf{CAGAD:} This method uses a graph pointer network to identify heterogeneous anomalies—that is, nodes embedded in neighborhoods dominated by normal nodes. It generates counterfactual representations by aggregating information from unseen neighbors, thereby enhancing anomaly detection capabilities in an unsupervised manner.

    \item \textbf{S-GAD:} Proposes a semi-supervised generative graph anomaly detection method that utilizes two pieces of prior knowledge—the asymmetric local affinity and egocentric proximity of anomalous nodes—to generate high-quality pseudo-anomalous nodes, thereby training a more discriminative single-class classifier.

    \item \textbf{SmoothGNN:} Having discovered that the features of anomalous nodes are more difficult to smooth than those of normal nodes, the authors propose a spectral graph neural network that combines individual and smoothing modes for unsupervised node anomaly detection.

    \item \textbf{GCTAM:} We propose a truncation-based affinity maximization model that combines global and contextual approaches. By using contextual truncation to reduce the affinity of anomalies and global truncation to enhance the affinity of normal nodes, we improve the performance of unsupervised graph anomaly detection.

    \item \textbf{ARC:} This is a general-purpose graph anomaly detection framework based on context-aware learning, designed to detect anomalies across different datasets using a single model without the need for specific fine-tuning. It utilizes a cross-attention mechanism to reconstruct the embeddings of query nodes based on a small number of normal context samples, and instantly quantifies the degree of anomaly for nodes in a new graph by calculating the drift distance between the original embeddings and the reconstructed embeddings.

    \item \textbf{UNPrompt:} This is a zero-shot, general-purpose GAD method that unifies node attributes across different graphs through coordinate-level normalization and learns transferable normal/abnormal patterns via neighborhood prompt learning. The method performs anomaly detection by measuring the predictability of latent attributes, without requiring any training or annotation of the target graph.

    \item \textbf{AnomalyGFM:} This is a graph-based model for graph anomaly detection (GAD) that supports zero-shot inference and few-shot prompt-based fine-tuning on diverse graph datasets. The model’s core mechanism involves pre-training to align data-independent, learnable prototypes of normal and anomalous categories with node representation residuals (i.e., the representation deviations between a node and its neighbors). This alignment projects node information into a unified residual feature space, thereby enabling consistent and effective measurement of a node’s anomaly level across different graph structures.

    \item \textbf{IA-GGAD:} This is an end-to-end zero-shot general-purpose graph anomaly detection framework designed to overcome two core challenges in cross-domain detection: feature space shift (FSS) and graph structure shift (GSS). To address these challenges, the model combines two key components: an anomaly-driven graph invariant learning module, which learns domain-invariant node representations to solve the FSS problem; and a structure-insensitive affinity learning module, which captures cross-domain structural correspondences via affinity features to solve the GSS problem. The framework can directly predict anomalies on unseen graphs without any retraining or fine-tuning on target domain data.

\end{itemize}

\subsection{Evaluation Details}
\label{app:D.3}

We implement GRAND with PyTorch and DGL. All experiments are conducted on a server with a single NVIDIA GeForce RTX 4090 GPU with 24GB memory. 

\noindent\textbf{Cross-domain Evaluation Protocol.} The model is jointly trained on four source domain datasets (PubMed, Flickr, Questions, YelpChi). The model can only observe the topology and ground truth labels of the source domains, and has no access to any data or prior knowledge from the target domains. The trained, fixed model is directly deployed to eight unseen target graphs for detection. During inference, the model relies only on a small number of normal nodes in the target graphs (i.e., a normal support set of $K=10$) to activate the Few-Shot Domain Shift Calibration module, without any backpropagation or gradient updates. Receiver Operations Feature Area Under the Curve (AUROC) and Precision-Recall Area Under the Curve (AUPRC) are used.

\noindent\textbf{Hyperparameters.} We define a reasonable hyperparameter search space for \ourmethod. After determining the optimal configuration on the source domain validation set through grid search, the model remains absolutely fixed across all eight target test maps, without special tuning for any single target domain. The specific range is as follows:
\begin{itemize}
    \item Hidden layer dimension: $\{64, 128, 256, 512, 1024\}$
    \item Number layer of Graph Encoder: $\{1, 2, 3, 4\}$
    \item Dropout rate: $\{0, 0.1, 0.2, 0.3, 0.4, 0.5, 0.6, 0.7\}$
    \item Learning rate: floats between $10^{-5}$ and $10^{-2}$  
    \item Weight decay: floats between $10^{-6}$ and $10^{-3}$
    \item Multi-hop propagation order: $\{1, 2, 3, 4\}$
    \item Normal prototype cluster number: $\{1, 2, 4, 8, 16\}$
\end{itemize}

Specifically, we set the role-loss weight \(\lambda = 0.1\) to balance the reduction of role-dependence and the preservation of transferable anomaly information. The default fusion weight is \(\alpha = 0.3\), accompanied by score-based adjustments to improve cross-domain robustness. The calibration coefficient \(\beta\) is dynamically determined based on the reliability of the target normal support nodes.

\section{Implementation Details}
\label{app:B}
\subsection{Generalist GAD Pipeline} 
In this section, we briefly introduce the implementation of our backbone utilized in the main experiment. Notice that~\ourmethod is backbone-agnostic and can be adapted to other pre-trained generalist GAD backbones. 

\noindent\textbf{Feature Alignment.} As different graph datasets can have distinct feature dimensions and semantics, it is necessary to align their node features into a unified space. Following ARC, we first apply PCA to project the input attributes into a unified dimensional space and then reorder the projected dimensions according to their importance: 
\begin{equation} \widehat{\mathbf{X}}=\operatorname{PCA}(\mathbf{X}), \qquad \mathbf{X}_{\text{aligned}} = \operatorname{Reorder}(\widehat{\mathbf{X}}). \end{equation} Here, $\operatorname{Reorder}(\cdot)$ ranks the projected dimensions by how they disrupt local smoothness over the graph, placing dimensions with stronger neighborhood variation first. Together, these operations align feature dimensionality and semantics in a training-free manner, providing a unified input space for subsequent knowledge extraction. 

\noindent\textbf{Generalizable Knowledge Extraction.} Given the aligned feature space, we employ a feature encoder to extract node representations for anomaly detection: \begin{equation} \mathbf{H}^{(0)} = \operatorname{Encoder}_{\theta} \left( \mathbf{X}_{\text{aligned}}, \mathcal{G} \right), \end{equation} where $\theta$ encodes the generalizable anomaly knowledge learned from the source graphs and subsequently applied to unseen graphs. In our implementation, we instantiate the encoder as an MLP to avoid representation oversmoothing and dependence on source-specific neighborhood aggregation patterns~\cite{zhang2021graphless,pan2026correcting}, which may hinder cross-domain generalization~\cite{gao2023alleviating}. 

\noindent\textbf{Anomaly Scoring.} Given the extracted node representations, we employ a parameter-free scorer to quantify each node's deviation from its local neighborhood. Specifically, for each node $v$, we compute its average cosine and Euclidean distances from its neighbors: \begin{equation} s_v^{\text{cos}} = \frac{1}{|\mathcal{N}(v)|} \sum_{u\in\mathcal{N}(v)} \left( 1- \frac{ {\mathbf{h}_v^{(0)}}^\top\mathbf{h}_u^{(0)} }{ \|\mathbf{h}_v^{(0)}\|_2 \|\mathbf{h}_u^{(0)}\|_2 } \right), \end{equation} \begin{equation} s_v^\text{euc} = \frac{1}{|\mathcal{N}(v)|} \sum_{u\in\mathcal{N}(v)} \left\| \mathbf{h}_v^{(0)} - \mathbf{h}_u^{(0)} \right\|_2. \end{equation} The cosine distance captures directional inconsistency in the representation space, whereas the Euclidean distance measures absolute representation deviation. We normalize and combine the two complementary scores as: \begin{equation} s_v = \operatorname{Norm} \left( s_v^{\text{cos}} \right) + \operatorname{Norm} \left( s_v^\text{euc} \right), \end{equation} where $\operatorname{Norm}(\cdot)$ denotes min-max normalization over all nodes in the input graph. As the scoring function contains no trainable parameters, it can be directly applied to unseen graphs without additional adaptation. 

\noindent\textbf{Training.} For the backbone utilized in our implementation, we optimize the neighborhood-deviation objective: 

\begin{equation}
\mathcal{L}_{\text{pre}} = \frac{1}{|\mathcal{N}^{+}|} \sum_{v\in\mathcal{N}^{+}}
s_v^{\text{cos}} \quad+
\frac{1}{|\mathcal{N}^{-}|}
\sum_{v\in\mathcal{N}^{-}}
s_v^{\text{cos}},
\end{equation}
where $s_v^{\text{cos}}$ denotes the cosine distance between node $v$ and its neighborhood. This objective encourages normal nodes to remain consistent with their neighborhoods while separating anomalous nodes from their surrounding contexts, thereby establishing the initial anomaly detection capability.

\subsection{Implementation details of adaptation}

While grid search is the go-to choice for determining hyperparameters, choosing the optimal one may be challenging when limited validation data is available.  Therefore, in this subsection, we provide a heuristic-based method to determine the fusion weight $\alpha$ based on few-shot normal supervision, which not only eliminates the need to search trade-off parameters, but also enables the model to automatically balance the anomaly score from two branches on different graphs, thereby enabling better adaptation.

\label{app:B.2}

\noindent\textbf{Few-shot Driven Reliability Evaluation.} To provide anchors for estimating the contributions of each branch, we extract nodes where the predictions of the two branches are consistent to construct a pseudo-normal consensus set $c_{norm}$ and a pseudo-abnormal consensus set $\mathcal{C}_{abn}$. Let $s\in[0,1]^N$ be the normalized abnormal score vector output by the residual branch or topological branch on the target graph. Combined with a small number of normal anchor points $S_{support}$ from the target domain, we calculate and evaluate the following three key reliability signals:

Score Gap: The difference between the mean scores for pseudo-abnormal and pseudo-normal cases:
\begin{equation}Gap(\mathcal{S})=\frac{1}{|\mathcal{C}_{abn}|}\sum_{v\in\mathcal{C}_{abn}}S_{v}-\frac{1}{|\mathcal{C}_{norm}|}\sum_{u\in\mathcal{C}_{norm}}S_{u}\end{equation}

Support Rank: The known percentile rank of a normal support node:
\begin{equation}Rank_{support}(\mathcal{S})=\frac{1}{\left|S_{support}\right|}\sum_{v\in S_{support}}\frac{\mathrm{Rank}(\mathcal{S}_v)}{N-1}\end{equation}

Here, Rank$(S_v)\in\{0,1,...,N-1\}$ is the index of node v’s score, sorted in ascending order among all $N$ nodes in the graph. The lower this value, the more accurately the branch classifies normal nodes.

Rank Correlation: The Spearman correlation between the predicted scores of the two branches:
\begin{equation}
\begin{split}
&Corr(\mathcal{S}^{res},\mathcal{S}^{topo}) \\
&= \frac{\sum_{i=1}^{N}\left(R_{i}^{res}-\bar{R}^{res}\right)\left(R_{i}^{topo}-\bar{R}^{topo}\right)}{\sqrt{\sum_{i=1}^{N}\left(R_{i}^{res}-\bar{R}^{res}\right)^{2}} \sqrt{\sum_{i=1}^{N}\left(R_{i}^{topo}-\bar{R}^{topo}\right)^{2}}}
\end{split}
\end{equation}

Here, $R^{res}$ and $R^{topo}$ are the ranking vectors corresponding to the scores, respectively, and $\bar{R}$ is the mean of the rankings.

\noindent\textbf{Voting-based fusion weight calculation} 
To convert the aforementioned reliability signals into fusion weights, we employ a lightweight voting mechanism: it compares the score intervals and support set rankings of the two branches, evaluates their rank correlation and consistency, and checks the direction of the local adaptation gain to accumulate votes for the branch with better performance. The vote distribution is mapped to discrete candidate fusion coefficient values according to a predefined strategy, supplemented by a safety fallback mechanism—when a candidate $\alpha$ deviates from the baseline in terms of damage intervals, rankings, or correlation metrics, the system automatically reverts to the baseline $\alpha$ to ensure the robustness of the fusion decision.

\begin{table*}[t]
\centering
\setlength{\tabcolsep}{4pt}
\renewcommand{\arraystretch}{1.05}
\resizebox{\textwidth}{!}{%
\begin{tabular}{l|cccccccc|c}
\toprule
\textbf{Method} & \textbf{ACM} & \textbf{Facebook} & \textbf{Amazon} & \textbf{Cora} & \textbf{CiteSeer} & \textbf{BlogCatalog} & \textbf{Reddit} & \textbf{Weibo} & \textbf{Rank} \\ \midrule
\multicolumn{10}{c}{\textbf{GAD Methods}} \\ \midrule
GCN(2017)        & 5.27 $\pm$ 1.12 & 1.59 $\pm$ 0.11 & 6.96 $\pm$ 2.04 & 7.41 $\pm$ 1.55 & 6.40 $\pm$ 1.40 & 7.44 $\pm$ 1.07 & 3.39 $\pm$ 0.39 & 67.21 $\pm$ 15.20 & 12.75 \\
GAT(2018)        & 4.70 $\pm$ 0.75 & 3.14 $\pm$ 0.37 & 15.74 $\pm$ 17.85 & 6.49 $\pm$ 0.84 & 5.58 $\pm$ 0.62 & 12.81 $\pm$ 2.08 & 3.73 $\pm$ 0.54 & 33.34 $\pm$ 9.80 & 10.38 \\
DOMINANT(2019)   & 15.59 $\pm$ 2.69 & 2.95 $\pm$ 0.06 & 6.11 $\pm$ 0.29 & 12.75 $\pm$ 0.71 & 13.85 $\pm$ 2.34 & 35.22 $\pm$ 0.87 & 3.49 $\pm$ 0.44 & \best{81.47 $\pm$ 0.22} & 7.38 \\
BGNN(2021)       & 3.48 $\pm$ 1.33 & 3.81 $\pm$ 2.12 & 7.51 $\pm$ 0.58 & 4.90 $\pm$ 1.27 & 3.91 $\pm$ 1.01 & 5.73 $\pm$ 1.47 & 3.52 $\pm$ 0.50 & 30.26 $\pm$ 29.98 & 13.88 \\
BWGNN(2022)      & 7.14 $\pm$ 0.20 & 2.54 $\pm$ 0.63 & 13.12 $\pm$ 11.82 & 7.25 $\pm$ 0.80 & 6.35 $\pm$ 0.73 & 8.99 $\pm$ 1.12 & 3.69 $\pm$ 0.81 & 12.13 $\pm$ 0.71 & 12.00 \\
GHRN(2023)       & 5.61 $\pm$ 0.71 & 2.41 $\pm$ 0.62 & 7.54 $\pm$ 2.01 & 9.56 $\pm$ 2.40 & 7.79 $\pm$ 2.01 & 10.94 $\pm$ 2.56 & 3.24 $\pm$ 0.33 & 28.53 $\pm$ 7.38 & 11.63 \\
CoLA(2021)       & 7.31 $\pm$ 1.45 & 1.90 $\pm$ 0.68 & 11.06 $\pm$ 4.45 & 11.41 $\pm$ 3.51 & 8.33 $\pm$ 3.73 & 6.04 $\pm$ 0.56 & 3.71 $\pm$ 0.67 & 7.59 $\pm$ 3.26 & 11.75 \\
HCM-A(2022)      & 4.01 $\pm$ 0.61 & 2.08 $\pm$ 0.60 & 5.87 $\pm$ 0.07 & 5.78 $\pm$ 0.76 & 4.18 $\pm$ 0.75 & 6.89 $\pm$ 0.34 & 3.18 $\pm$ 0.23 & 21.91 $\pm$ 11.78 & 15.63 \\
TAM(2023)        & 23.20 $\pm$ 2.36 & \third{8.40 $\pm$ 0.97} & 10.75 $\pm$ 3.10 & 11.18 $\pm$ 0.75 & 11.55 $\pm$ 0.44 & 10.57 $\pm$ 1.17 & 3.94 $\pm$ 0.13 & 16.46 $\pm$ 0.09 & 8.13 \\
CAGAD(2024)      & 7.97 $\pm$ 4.67 & 2.61 $\pm$ 0.79 & 3.49 $\pm$ 0.73 & 5.31 $\pm$ 3.20 & 3.85 $\pm$ 1.60 & 6.40 $\pm$ 3.06 & \best{13.56 $\pm$ 18.91} & 20.95 $\pm$ 18.34 & 12.81 \\
S-GAD(2024)      & 9.72 $\pm$ 2.18 & 3.44 $\pm$ 1.05 & 7.37 $\pm$ 1.96 & 4.65 $\pm$ 0.50 & 3.72 $\pm$ 0.30 & 22.95 $\pm$ 6.54 & 4.25 $\pm$ 0.21 & 52.42 $\pm$ 4.13 & 11.00 \\
SmoothGNN(2025)  & 11.60 $\pm$ 3.32 & 2.52 $\pm$ 0.34 & 20.35 $\pm$ 17.96 & 7.23 $\pm$ 1.96 & 5.68 $\pm$ 1.71 & 18.64 $\pm$ 5.17 & 3.40 $\pm$ 0.24 & 28.68 $\pm$ 20.68 & 10.25 \\
GCTAM(2025)      & \third{48.09 $\pm$ 0.28} & \second{9.61 $\pm$ 0.96} & 13.71 $\pm$ 0.11 & 9.52 $\pm$ 0.69 & 10.29 $\pm$ 0.28 & 27.47 $\pm$ 0.54 & 4.34 $\pm$ 0.17 & 16.87 $\pm$ 1.31 & 6.50 \\ \midrule
\multicolumn{10}{c}{\textbf{GGAD Methods}} \\ \midrule
UNPrompt(2025)   & 10.45 $\pm$ 1.55 & 2.61 $\pm$ 0.45 & 10.27 $\pm$ 7.04 & 6.02 $\pm$ 0.20 & 4.47 $\pm$ 0.32 & 24.89 $\pm$ 3.25 & \third{5.15 $\pm$ 0.65} & 18.67 $\pm$ 4.33 & 10.19 \\
AnomalyGFM(2025) & 5.41 $\pm$ 0.69 & 5.48 $\pm$ 3.43 & 11.02 $\pm$ 5.59 & 8.65 $\pm$ 1.06 & 7.11 $\pm$ 0.97 & 10.44 $\pm$ 3.38 & 5.03 $\pm$ 0.39 & 37.15 $\pm$ 16.41 & 8.75 \\
ARC(2024)        & 40.62 $\pm$ 0.10 & 8.38 $\pm$ 2.39 & \third{44.25 $\pm$ 7.41} & \third{49.33 $\pm$ 1.64} & \third{45.77 $\pm$ 1.25} & \second{36.06 $\pm$ 0.18} & 4.48 $\pm$ 0.28 & 64.18 $\pm$ 0.55 & \third{3.75} \\
IA-GGAD(2025)    & \second{58.45 $\pm$ 1.32} & 6.55 $\pm$ 0.41 & \best{56.54 $\pm$ 10.50} & \third{52.47 $\pm$ 0.83} & \second{48.71 $\pm$ 1.39} & \third{35.52 $\pm$ 0.19} & 4.74 $\pm$ 0.48 & \second{70.95 $\pm$ 0.30} & \second{2.75} \\ \midrule
\textbf{GRAND(ours)} & \best{59.28 $\pm$ 1.47} & \best{14.76 $\pm$ 4.88} & \second{52.79 $\pm$ 10.15} & \best{61.82 $\pm$ 2.50} & \best{64.69 $\pm$ 2.52} & \best{39.12 $\pm$ 0.28} & \second{5.65 $\pm$ 0.28} & \third{70.15 $\pm$ 0.66} & \best{1.50} \\
\bottomrule
\end{tabular}%
}
\caption{Comparison of AUPRC (\%) across models. The best, second-best, and third-best models are highlighted in \best{gold}, \second{silver}, and \third{bronze} respectively.}
\label{tab:main_AUPRC}
\end{table*}

\section{More Experimental Results}
\label{app:E}

\subsection{Comparison Results in AUPRC}

\label{app:E.1}
To comprehensively evaluate the models’ cross-domain detection capabilities when handling extremely imbalanced data, Table~\ref{tab:main_AUPRC} presents the AUPRC performance of each method across eight target datasets.

Among the 17 comparison models, our method achieved the best average rank of 1.50, not only outperforming all traditional GAD baselines but also significantly outperforming the current generalist GAD models IA-GGAD (Rank 2.75) and ARC (Rank 3.75), and achieving the best performance on five datasets.

As can be clearly observed from the table, traditional GAD methods—whether supervised/semi-supervised (e.g., GCN, BGNN) or unsupervised (e.g., CoLA, TAM)—tend to degrade in performance during cross-domain inference. This is because, in the target graph, both the distribution of node roles and the normality manifold may change, making it difficult to directly transfer the discriminative cues that are effective in the source domain. Although some unsupervised models (such as DOMINANT) perform exceptionally well on specific datasets (e.g., Weibo, with an AUPRC of 81.47\%) due to particular anomaly patterns, their overall ranking (7.38) highlights their limitations in complex, multi-source scenarios. Existing Generalist GAD methods primarily model domain differences from the perspective of coarser-grained attributes or structural shifts, making it difficult to fully capture the entity-level shifts where anomalies actually occur. Compared to state-of-the-art Generalist GAD frameworks, our method achieves a breakthrough in performance on citation networks (e.g., Cora 61.82\%, CiteSeer 64.69\%). This advantage stems primarily from the ERIL and NMIL approaches proposed in this paper: the former enables the model to learn more role-invariant knowledge by mitigating source-domain-specific role a priori biases; the latter reduces the model’s reliance on source-domain-specific combinations of normal semantics by modeling the normality manifold using multiple prototypes.

\begin{table*}[t]
\centering
\small                              
\setlength{\tabcolsep}{4pt}        
\begin{tabular}{l|ccccccc}         
\toprule
\textbf{Method} & \textbf{Cora} & \textbf{CiteSeer} & \textbf{ACM} & \textbf{Blogcatalog} & \textbf{Facebook} & \textbf{weibo} & \textbf{Reddit} \\
\midrule
\multicolumn{8}{c}{\textbf{Generalist GAD Methods (AUROC)}} \\
\midrule
ARC               & 87.45 ± 0.74 & 90.95 ± 0.59 & 79.88 ± 0.28 & 74.76 ± 0.06 & 67.56 ± 1.60 & 88.85 ± 0.14 & {\color[HTML]{C88A00}\textbf{60.04 ± 0.69}} \\
ARC+ERIL          & 87.52 ± 0.46 & 91.58 ± 0.43 & 94.84 ± 1.75 & 75.28 ± 0.77 & 69.20 ± 2.28 & 89.20 ± 0.14 & 53.88 ± 2.22 \\
ARC+NMIL          & 87.65 ± 0.34 & 91.37 ± 0.40 & 80.76 ± 0.18 & 74.99 ± 0.16 & 68.53 ± 1.45 & 89.38 ± 0.16 & 59.43 ± 1.47 \\
ARC+ERIL+NMIL     & {\color[HTML]{C88A00}\textbf{87.86 ± 0.32}} & {\color[HTML]{C88A00}\textbf{91.75 ± 0.30}} & {\color[HTML]{C88A00}\textbf{95.01 ± 0.98}} & {\color[HTML]{C88A00}\textbf{75.49 ± 0.66}} & {\color[HTML]{C88A00}\textbf{69.71 ± 1.87}} & {\color[HTML]{C88A00}\textbf{89.76 ± 0.17}} & 55.95 ± 0.85 \\
\midrule

IA-GGAD           & 88.68 ± 0.53 & 91.83 ± 0.43 & 93.49 ± 0.57 & 75.28 ± 0.21 & 80.03 ± 1.09 & 91.18 ± 0.22 & {\color[HTML]{C88A00}\textbf{60.29 ± 1.91}} \\
IA-GGAD+ERIL      & 89.17 ± 0.53 & 92.47 ± 0.25 & 94.61 ± 0.34 & 75.43 ± 1.38 & 80.88 ± 1.61 & 91.35 ± 0.34 & 57.18 ± 2.29 \\
IA-GGAD+NMIL      & 88.91 ± 0.30 & 91.95 ± 0.32 & 93.74 ± 0.20 & 75.34 ± 0.16 & 80.58 ± 1.19 & 91.46 ± 0.15 & 59.51 ± 1.16 \\
IA-GGAD+ERIL+NMIL & {\color[HTML]{C88A00}\textbf{89.29 ± 0.43}} & {\color[HTML]{C88A00}\textbf{92.67 ± 0.23}} & {\color[HTML]{C88A00}\textbf{95.12 ± 0.28}} & {\color[HTML]{C88A00}\textbf{75.52 ± 1.12}} & {\color[HTML]{C88A00}\textbf{81.41 ± 1.83}} & {\color[HTML]{C88A00}\textbf{91.79 ± 0.17}} & 57.13 ± 2.32 \\
\midrule
\multicolumn{8}{c}{\textbf{Generalist GAD Methods (AUPRC)}} \\
\midrule
ARC               & 49.33 ± 1.64 & 45.77 ± 1.25 & 40.62 ± 0.10 & 36.06 ± 0.18 & 8.38 ± 2.39 & 64.18 ± 0.55 & {\color[HTML]{C88A00}\textbf{4.48 ± 0.28}} \\
ARC+ERIL          & 49.08 ± 1.36 & 46.60 ± 1.02 & 53.51 ± 1.43 & 37.16 ± 0.29 & 9.90 ± 1.40 & 64.51 ± 0.51 & 4.11 ± 0.37 \\
ARC+NMIL          & 49.54 ± 1.04 & 46.29 ± 0.66 & 41.24 ± 0.19 & 36.51 ± 0.26 & 9.16 ± 1.12 & 64.32 ± 0.39 & 4.23 ± 0.29 \\
ARC+ERIL+NMIL     & {\color[HTML]{C88A00}\textbf{49.83 ± 1.10}} & {\color[HTML]{C88A00}\textbf{46.79 ± 0.87}} & {\color[HTML]{C88A00}\textbf{53.99 ± 0.67}} & {\color[HTML]{C88A00}\textbf{37.45 ± 0.30}} & {\color[HTML]{C88A00}\textbf{11.14 ± 1.70}} & {\color[HTML]{C88A00}\textbf{65.05 ± 0.42}} & 4.28 ± 0.19 \\
\midrule
IA-GGAD           & 52.47 ± 0.83 & 48.71 ± 1.39 & 58.45 ± 1.32 & 35.52 ± 0.19 & 6.55 ± 0.41 & 70.95 ± 0.30 & 4.74 ± 0.48 \\
IA-GGAD+ERIL      & 52.85 ± 1.36 & 49.64 ± 1.17 & 60.67 ± 2.22 & 35.60 ± 0.21 & 6.83 ± 0.37 & 71.48 ± 0.28 & {\color[HTML]{C88A00}\textbf{4.85 ± 0.44}} \\
IA-GGAD+NMIL      & 52.59 ± 1.25 & 49.42 ± 1.13 & 58.83 ± 1.36 & 35.71 ± 0.20 & 7.12 ± 0.41 & 71.21 ± 0.23 & 4.63 ± 0.24 \\
IA-GGAD+ERIL+NMIL & {\color[HTML]{C88A00}\textbf{53.29 ± 1.11}} & {\color[HTML]{C88A00}\textbf{50.01 ± 1.24}} & {\color[HTML]{C88A00}\textbf{61.74 ± 2.18}} & {\color[HTML]{C88A00}\textbf{35.93 ± 0.24}} & {\color[HTML]{C88A00}\textbf{7.64 ± 0.42}} & {\color[HTML]{C88A00}\textbf{71.80 ± 0.32}} & 4.78 ± 0.46 \\
\bottomrule
\end{tabular}
\caption{Performance comparison of the migration module across different baselines on various datasets (mean ± standard deviation; \best{bold} text indicates the best result).}
\label{tab:backbone_full}
\end{table*}

\subsection{Quantitative Details of the Offset Metric}
\label{app:E.2}
To evaluate the two major challenges, Entity Role Shift and Normality Manifold Shift, on the datasets, this paper provides calculation formulas for both entity role shift and normality manifold shift based on empirical distributions in the feature space.

\noindent\textbf{Calculation of the ERS Score.} The ERS Score is designed to measure differences in the distribution of normal nodes across domains within the local topological role space. Given the topological role descriptor matrices $R_\mathrm{s}$ and $R_t$ for normal nodes in the source and target domains, respectively, we first standardize them using the mean $\mu_\mathrm{s}$ and standard deviation $\sigma_s$ of the source domain to eliminate differences in units:
\begin{equation}R_s^{^{\prime}}=\frac{R_s-\mu_s}{\sigma_s+\epsilon},\quad R_t^{^{\prime}}=\frac{R_t-\mu_s}{\sigma_s+\epsilon}\end{equation}

Next, we extract the mean vector $\mu(\cdot)$ and the standard deviation vector $\sigma(\cdot)$ of the normalized distributions, respectively. The final ERS Score is defined as the sum of the Euclidean distances between the source distribution and the target distribution in terms of the first moment (mean) and the second moment (standard deviation):
\begin{equation}\mathrm{ERS~Score}=\parallel\mu\left(R_s^{^{\prime}}\right)-\mu\left(R_t^{^{\prime}}\right)\parallel_2+\parallel\sigma\left(R_s^{^{\prime}}\right)-\sigma\left(R_t^{^{\prime}}\right)\parallel_2\end{equation}

To quantify the effectiveness of the ERIL module in mitigating ERS, we have introduced the following evaluation metrics:
\begin{itemize}
    \item \textbf{Raw Corr:} The Spearman rank correlation between the norm of the raw context embedding and the role descriptors. A higher value indicates that the context embedding is more severely affected by role information.
    
    \item \textbf{Calibrated Corr:} The rank correlation between the norm of the calibrated context embedding and the role descriptors after ERIL bias elimination.
    
    \item \textbf{Reduction Ratio:} The percentage decrease in correlation, calculated using formula $\frac{\text{Raw Corr-Calibrated Corr}}{\text{Raw Corr}} \times 100\%$. This metric reflects the ERIL module's ability to decouple role information from the context embedding.
\end{itemize}

\noindent\textbf{Calculation of the NMS Score.} The NMS Score is designed to measure the geometric separation between the source and target normality manifolds after ERIL calibration. For the normal residual sets $Z_\mathrm{s}$ and $Z_t$ of the source and target domains, respectively, we first compute their empirical centers $C$ and average diffusion radii $r$:
\begin{equation}C=\frac{1}{|Z|}\sum_{z\in Z}z,\quad r=\frac{1}{|Z|}\sum_{z\in Z}\|z-C\|_2\end{equation}

This yields the source-domain statistic $(C_s,r_s)$ and the target-domain statistic $(C_t,r_t)$.

The NMS Score is quantified by combining the central displacement (normalized by the source domain radius) and the scale displacement (the logarithm of the radius ratio) of the target manifold:
\begin{equation}\mathrm{NMS~Score}=\frac{\parallel C_t-C_s\parallel_2}{r_s}+\left|\ln\left(\frac{r_t+\epsilon}{r_s+\epsilon}\right)\right|\end{equation}

To quantify the effectiveness of the Few-Shot Domain Shift Calibration module in mitigating NMS, we have introduced the following evaluation metrics:
\begin{itemize}
    \item \textbf{Raw Gap:} The average raw anomaly score calculated for normal nodes in the target domain based on the source prior center, without applying any manifold adaptation mechanism.
    
    \item \textbf{Calibrated Gap:} The final average anomaly score for normal nodes in the target domain after introducing calibration module to dynamically and safely offset and adapt the manifold center.
    
    \item \textbf{Reduction Ratio:} Measures the relative percentage reduction in the anomaly gap of target normal nodes before and after applying the calibration module. The formula is: $\text{Reduction Ratio}=\frac{\text{Raw Gap-NRMA Gap}}{\mathrm{Raw~Gap}}\times100\%$.
\end{itemize}

\subsection{Additional Analysis on shifts }
\label{app:E.3}
To further verify the two core modules in~\ourmethod, we integrate Entity Role-Invariant Learning and Normality Manifold-Invariant Learning into two representative Generalist GAD backbones, ARC and IA-GGAD, and report the performance comparison in terms of AUROC and AUPRC, as shown in Table~\ref{tab:backbone_full}. The results demonstrate that both modules can be flexibly incorporated into existing backbones to improve cross-domain generalization, either individually or in combination. For example, on the ACM dataset, ERIL improves ARC from 79.88\% to 94.84\% and IA-GGAD from 93.49\% to 94.61\%. Adding NMIL on top of ERIL yields further gains, reaching 95.01\% and 95.12\% on ACM, respectively. In terms of AUPRC, incorporating ERIL alone improves ARC from 40.62\% to 53.51\% and IA-GGAD from 58.45\% to 60.67\% on ACM, while the addition of NMIL further elevates them to 53.99\% and 61.74\%, respectively. This confirms that ERIL and NMIL serve as complementary, backbone-agnostic modules. Both modules can be flexibly deployed to enhance the cross-domain generalizability of existing Generalist GAD methods.

\begin{table*}[htbp]
\centering
\resizebox{\textwidth}{!}{%
\begin{tabular}{l|cccccccc}
\toprule
\textbf{Method} & \textbf{Cora} & \textbf{CiteSeer} & \textbf{ACM} & \textbf{Blogcatalog} & \textbf{Facebook} & \textbf{Weibo} & \textbf{Reddit} & \textbf{PubMed} \\ 
\midrule
\multicolumn{9}{c}{\textbf{Generalist GAD Methods (AUROC)}} \\ 
\midrule
ARC(2024)       & 87.17 $\pm$ 0.47 & 91.24 $\pm$ 0.51 & 79.92 $\pm$ 0.26 & 74.27 $\pm$ 0.50 & 68.74 $\pm$ 0.89 & 88.77 $\pm$ 0.18 & 59.02 $\pm$ 1.46 & 85.63 $\pm$ 0.16 \\
IA-GGAD(2025)   & 88.35 $\pm$ 0.34 & 92.01 $\pm$ 0.25 & 92.11 $\pm$ 0.32 & 74.55 $\pm$ 0.29 & \textbf{80.27 $\pm$ 1.19} & 91.57 $\pm$ 0.34 & 59.13 $\pm$ 0.96 & 89.24 $\pm$ 0.23 \\ \midrule
\textbf{GRAND(ours)} & \textbf{92.41 $\pm$ 0.69} & \textbf{95.61 $\pm$ 0.25} & \textbf{93.88 $\pm$ 1.25} & \textbf{74.90 $\pm$ 0.16} & 79.82 $\pm$ 2.94 & \textbf{93.34 $\pm$ 0.09} & \textbf{59.93 $\pm$ 0.35} & \textbf{95.90 $\pm$ 0.83} \\ 
\midrule
\multicolumn{9}{c}{\textbf{Generalist GAD Methods (AUPRC)}} \\ 
\midrule
ARC(2024)       & 51.04 $\pm$ 1.12 & 47.01 $\pm$ 0.71 & 40.74 $\pm$ 0.09 & 35.56 $\pm$ 0.19 &  7.96 $\pm$ 1.37 & 64.45 $\pm$ 0.40 &  4.24 $\pm$ 0.28 & 33.88 $\pm$ 0.24 \\
IA-GGAD(2025)   & 48.52 $\pm$ 0.76 & 49.37 $\pm$ 1.05 & 54.25 $\pm$ 1.40 & 35.46 $\pm$ 0.48 &  5.86 $\pm$ 0.42 & \textbf{71.39 $\pm$ 0.23} &  4.34 $\pm$ 0.17 & 37.12 $\pm$ 0.27 \\ \midrule
\textbf{GRAND(ours)} & \textbf{59.28 $\pm$ 0.82} & \textbf{64.19 $\pm$ 2.33} & \textbf{56.05 $\pm$ 3.24} & \textbf{38.38 $\pm$ 0.55} & \textbf{9.70 $\pm$ 2.33} & 70.43 $\pm$ 0.52 & \textbf{4.98 $\pm$ 0.32} & \textbf{51.82 $\pm$ 5.02} \\ 
\bottomrule
\end{tabular}%
}
\caption{Comparison of Generalist GAD methods evaluated on AUROC and AUPRC (\%). The best results are highlighted in \textbf{bold}.}
\label{tab:main}
\end{table*}
\subsection{Few-shot Support Sensitivity Analysis.}
\label{app:E.4}
\begin{figure}[t]
    \centering
    \includegraphics[width=\columnwidth]{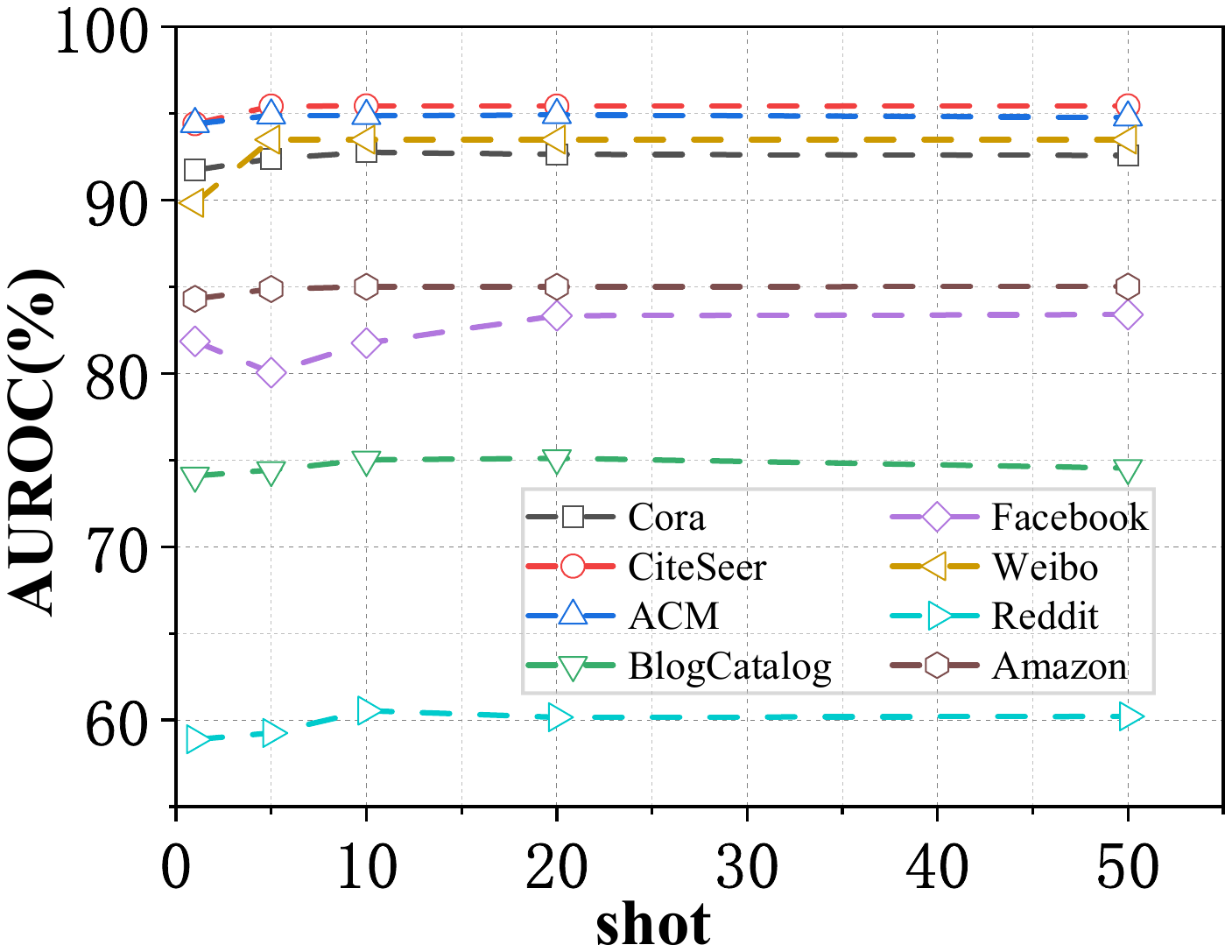}
    \caption{Few-shot Support Sensitivity Analysis.} 
    \label{fig:shot} 
\end{figure}

To verify the generalization robustness of~\ourmethod in scenarios where support set samples are scarce, we evaluated the impact of increasing the normal sample size (shot number) from 1 to 50 on anomaly detection performance. The experimental results are shown in Figure \ref{fig:shot}.
The experimental data exhibit a significant performance saturation trend on most datasets: Cora, CiteSeer, ACM, BlogCatalog, Amazon, and Weibo all reach peak performance when $shot \leq 10$; Weibo's performance is low at $shot = 1$ but stabilizes completely after $shot \geq 5$. Notably, Facebook is the only dataset exhibiting continuous improvement ($shot = 50$ improves by +1.65 AUROC and +2.06 AUPRC compared to $shot = 10$), which we attribute to its broader normality manifold—as a real-world social network with complex user behaviors, it requires more support samples to obtain a stable estimate of the target-domain normality center. Reddit peaks at $shot = 10$ and then slightly declines, possibly due to interference from boundary samples. These results demonstrate that Few-Shot Domain Shift Calibration has extremely high sample efficiency on most datasets.

\subsection{Validation of Generalization Capability across Diverse Source Domains}
\label{app:E.5}

To further validate the generalization robustness of the~\ourmethod model across different cross-domain transfer scenarios, we replaced the source-domain training set (trained jointly on cs, tolokers, photo, and tfinance) and conducted comparative experiments to evaluate cross-domain generalization. As shown in Table \ref{tab:main}, the experimental results indicate that, despite significant changes in the source domain distribution,~\ourmethod still demonstrated outstanding anomaly detection capabilities: on eight test datasets, it outperformed the state-of-the-art general-purpose graph anomaly detection frameworks ARC and IA-GGAD on most metrics, including AUROC and AUPRC. In particular, \ourmethod demonstrated significant performance advantages on datasets such as Cora (92.41\%), CiteSeer (95.61\%), and PubMed (95.90\%).

\subsection{Comprehensive ablation study and various variants}
\label{app:E.AE}
\begin{table*}[t] 
\centering

\resizebox{\textwidth}{!}{
\begin{tabular}{l|cccccccc}
\toprule
\textbf{Method} & \textbf{Cora} & \textbf{CiteSeer} & \textbf{ACM} & \textbf{BlogCatalog} & \textbf{Facebook} & \textbf{Weibo} & \textbf{Reddit} & \textbf{Amazon} \\ 
\midrule
backbone-only       & 88.53 ± 0.77 & 91.53 ± 0.27 & 88.12 ± 0.20 & 73.31 ± 0.20 & 78.46 ± 2.31 & 89.76 ± 0.51 & 57.13 ± 0.46 & 82.24 ± 2.40 \\
w/o ERIL            & 91.94 ± 0.79 & 92.64 ± 0.36 & 89.26 ± 0.22 & 74.11 ± 0.20 & 80.81 ± 2.64 & 92.52 ± 0.11 & 58.41 ± 0.48 & 84.55 ± 2.58 \\
w/o NMIL            & 90.82 ± 0.32 & 93.23 ± 0.26 & 94.64 ± 0.49 & 74.04 ± 0.20 & 78.48 ± 2.28 & 90.19 ± 0.51 & 57.36 ± 0.80 & 84.32 ± 2.50 \\
w/o FS Cali.        & 92.35 ± 0.51 & 95.31 ± 0.35 & 94.66 ± 0.61 & 74.83 ± 0.19 & \textbf{83.07 ± 3.38} & 90.41 ± 0.17 & 59.74 ± 0.78 & 84.83 ± 2.04 \\
w/o Role stat.      & 92.01 ± 0.77 & 92.64 ± 0.38 & 89.26 ± 0.20 & 74.12 ± 0.22 & 80.83 ± 2.69 & 92.52 ± 0.13 & 58.45 ± 0.47 & 84.55 ± 2.60 \\
backbone+IRM        & 89.09 ± 0.53 & 91.69 ± 0.44 & 89.28 ± 0.19 & 73.29 ± 0.20 & 79.56 ± 1.19 & 89.88 ± 0.17 & 56.85 ± 0.23 & 82.82 ± 3.20 \\
backbone+adv. heads & 88.51 ± 0.80 & 91.81 ± 0.35 & 88.10 ± 0.22 & 73.31 ± 0.21 & 78.52 ± 2.39 & 89.76 ± 0.50 & 57.15 ± 0.40 & 79.58 ± 2.59 \\
backbone+MMD        & 88.75 ± 0.80 & 91.65 ± 0.32 & 88.34 ± 0.18 & 73.40 ± 0.18 & 77.06 ± 2.18 & 89.63 ± 0.20 & 56.90 ± 0.44 & 85.25 ± 1.11 \\
GRAND               & \textbf{92.76 ± 0.46} & \textbf{95.44 ± 0.31} & \textbf{94.87 ± 0.71} & \textbf{75.02 ± 0.18} & 81.75 ± 4.13 & \textbf{93.49 ± 0.09} & \textbf{60.54 ± 1.12} & \textbf{85.00 ± 2.74} \\ 
\midrule
backbone-only       & 58.46 ± 2.67 & 60.74 ± 2.06 & 46.98 ± 0.31 & 36.56 ± 0.24 & 11.43 ± 2.28 & 67.27 ± 1.19 & 4.59 ± 0.28 & 50.81 ± 10.12 \\
w/o ERIL            & 59.48 ± 2.77 & 63.74 ± 2.86 & 47.38 ± 0.31 & 38.86 ± 0.41 & 12.81 ± 2.35 & 68.12 ± 0.64 & 4.99 ± 0.28 & 51.11 ± 10.12 \\
w/o NMIL            & 61.24 ± 2.36 & 62.52 ± 2.81 & 58.63 ± 0.85 & 36.74 ± 0.43 & 11.79 ± 2.22 & 67.45 ± 1.17 & 5.15 ± 0.27 & 52.31 ± 10.17 \\
w/o FS Cali.        & 60.52 ± 2.61 & 63.21 ± 2.05 & 58.93 ± 1.28 & 38.89 ± 0.44 & \textbf{16.05 ± 3.64} & 69.85 ± 1.13 & 5.41 ± 0.27 & 52.50 ± 10.71 \\
w/o Role stat.      & 59.48 ± 2.75 & 63.74 ± 2.86 & 47.38 ± 0.30 & 38.86 ± 0.39 & 12.80 ± 2.35 & 68.12 ± 0.68 & 4.99 ± 0.28 & 51.11 ± 10.14 \\
backbone+IRM        & 58.18 ± 2.22 & 62.09 ± 1.88 & 49.29 ± 0.30 & 36.52 ± 0.51 & 12.61 ± 2.33 & 68.20 ± 0.47 & 4.50 ± 0.17 & 50.97 ± 10.47 \\
backbone+adv. heads & 57.74 ± 2.99 & 61.12 ± 2.71 & 47.12 ± 0.30 & 36.56 ± 0.43 & 11.90 ± 2.27 & 67.86 ± 1.15 & 4.55 ± 0.20 & 48.51 ± 10.35 \\
backbone+MMD        & 58.65 ± 3.00 & 60.97 ± 2.70 & 47.28 ± 0.27 & 35.96 ± 0.59 & 9.28 ± 2.09 & 67.55 ± 1.15 & 4.52 ± 0.18 & 54.72 ± 9.08 \\
GRAND               & \textbf{61.82 ± 2.50} & \textbf{64.69 ± 2.52} & \textbf{59.28 ± 1.47} & \textbf{39.12 ± 0.28} & 14.76 ± 4.88 & \textbf{70.15 ± 0.66} & \textbf{5.65 ± 0.28} & \textbf{52.79 ± 10.15} \\ 
\bottomrule
\end{tabular}
}
\caption{Comprehensive ablation study and various model variants. The top half reports AUROC (\%), and the bottom half reports AUPRC (\%).} 
\label{tab:AE}
\end{table*}
Table~\ref{tab:AE} presents comprehensive ablation experiments and various regularization variants. Overall, GRAND achieved the best performance on both AUROC and AUPRC metrics across the vast majority of datasets. First, omitting ERIL or NMIL resulted in a decline in performance, confirming that mitigating role-based prior bias and normal reference bias is crucial for learning transferable anomaly knowledge. Second, omitting FS Cali. resulted in a significant performance drop on most datasets (such as Weibo and Reddit). Although it demonstrated competitive results on the Facebook dataset (which may be attributed to the specific distribution of under-sampled nodes in that dataset), finally, replacing our carefully designed role statistics with a generic representation (w/o Role stat.) also led to a significant decline, proving the effectiveness of our role statistics. Furthermore, we compared GRAND with several traditional domain generalization techniques integrated into the backbone network (backbone+IRM, backbone+adv. heads, backbone+MMD). These methods failed to deliver consistent improvements and, in some cases, even underperformed compared to the backbone-only baseline. This phenomenon highlights that traditional domain-invariant learning is insufficient for general GAD, and that entity-level offsets must be addressed.

\begin{figure}[t]
    \centering
    \includegraphics[width=0.85\columnwidth]{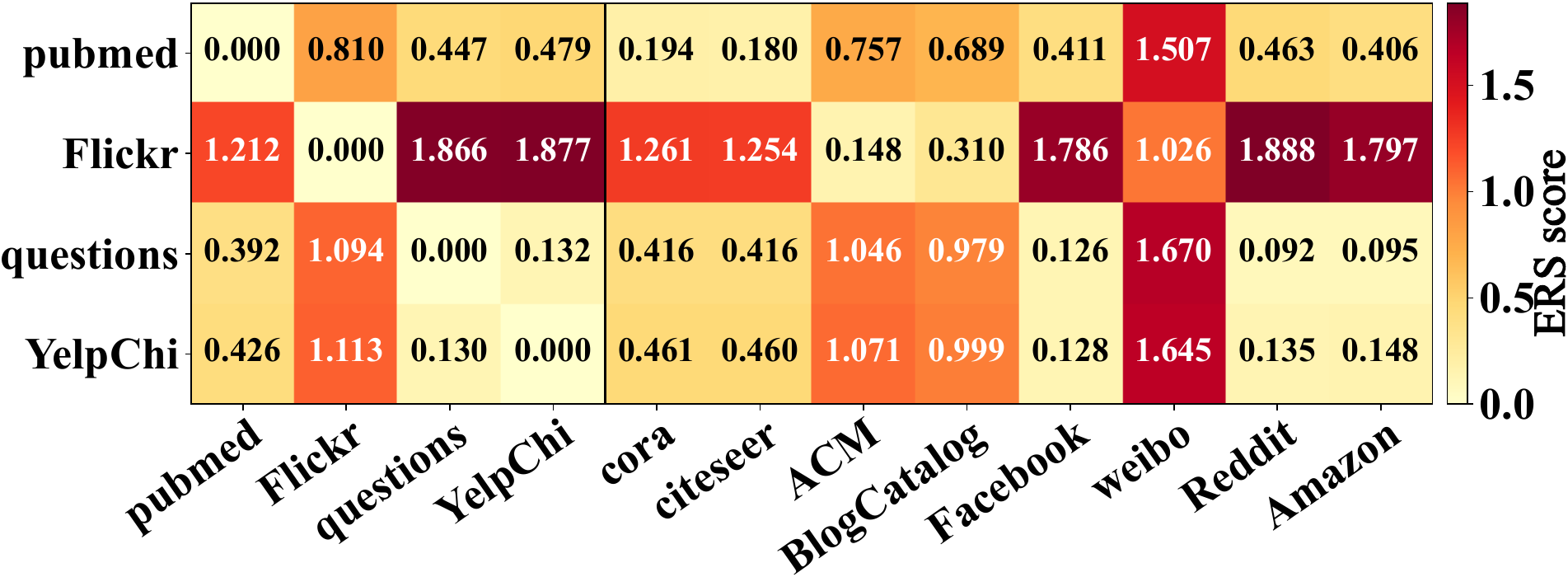}
    \vspace{0.1cm}
    
    \includegraphics[width=0.85\columnwidth]{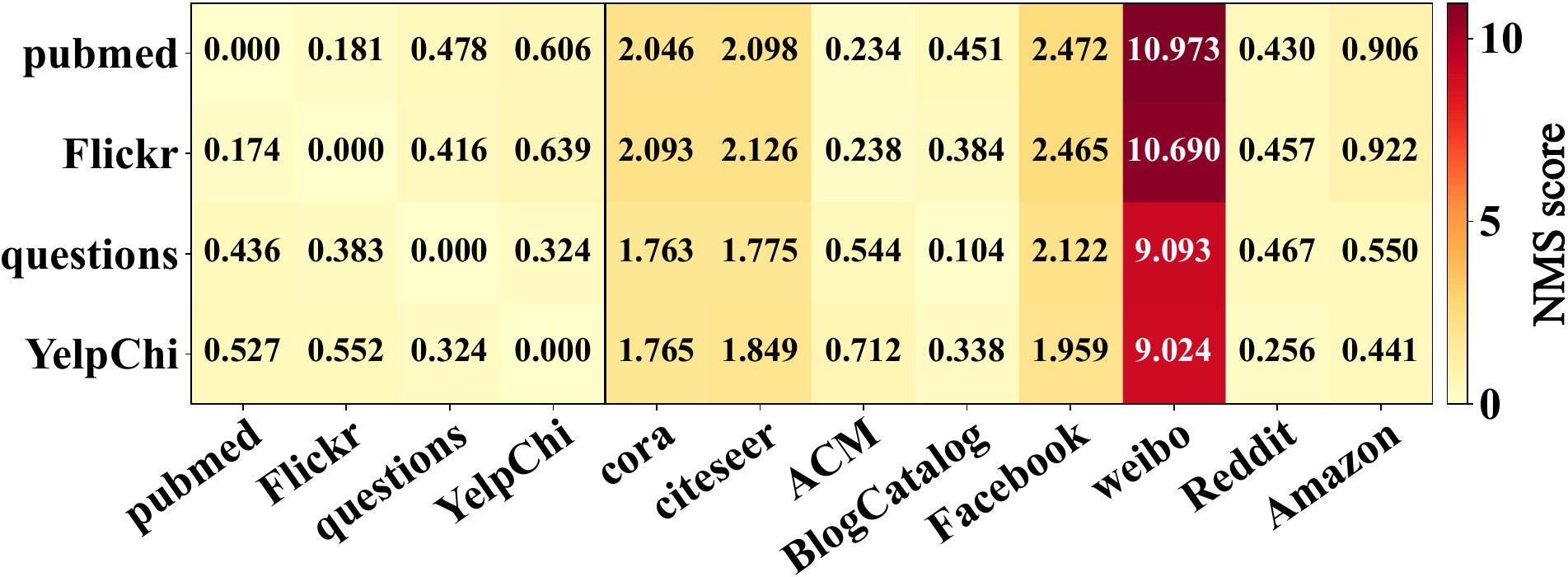}
    \caption{ERS Score (top) and NMS Score (bottom) heatmaps.}
    \label{fig:Score}
\end{figure}

\subsection{Visualization}
\label{app:E.6}
To investigate the existence and diversity of entity-level cross-domain shifts in generalist graph anomaly detection, we visualize the cross-domain heatmaps of Entity Role Shift and Normality Manifold Shift, as shown in Figure~\ref{fig:Score}. The results show that clear shifts exist between different source and target graphs in both entity roles and normality reference spaces, and the two types of shifts exhibit distinct distribution patterns. Some target graphs may share similar entity-role distributions with certain source graphs, while their normality manifolds still change substantially, indicating that entity role shift and normality manifold shift are not equivalent cross-domain factors. This observation further verifies that modeling domain shift only from attribute or structure perspectives is insufficient, and provides direct empirical evidence for introducing both ERIL and NMIL in~\ourmethod.


\end{document}